%% file: main.tex
\documentclass[10.5pt]{article}
\PassOptionsToPackage{hyphens}{url}
\usepackage{deepseek_report}

\usepackage{amsmath,amsthm}
\usepackage{algorithm}
\usepackage[noend]{algpseudocode}   %
\usepackage{latexml}
\usepackage{xspace}
\usepackage{placeins}
\usepackage[normalem]{ulem}

\graphicspath{{figures/}}

\newenvironment{packeditemize}{
\begin{list}{$\bullet$}{
\setlength{\itemsep}{2pt}
\setlength{\labelwidth}{8pt}
\setlength{\leftmargin}{14pt}
\setlength{\labelsep}{4pt}
\setlength{\listparindent}{0pt}
\setlength{\parsep}{1pt}
\setlength{\parskip}{2pt}
\setlength{\topsep}{3pt}}}{\end{list}}

\input{macros}

\input{theory/theory_macros}

\input{theory/theory_numbers}

\reporteyebrow{\sysname\ Technical Report}
\reportshorttitle{\sysname: Concurrent Local MoE Serving with Dynamic Right-Sized Batching}
\reportdate{December 2026}
\reportauthors{%
  \textbf{Nengneng Yu}$^{1,*}$,\;
  \textbf{Peiqing Chen}$^{1,*}$,\;
  \textbf{Yuchen You}$^{1}$,\;
  \textbf{Sixian Xiong}$^{1}$,\;
  \textbf{Yibo Zhao}$^{1}$,\;
  \textbf{Lin Yang}$^{2}$,\;
  \textbf{Zaoxing Liu}$^{1}$%
}
\reportaffiliations{$^{1}$University of Maryland, College Park \qquad $^{2}$University of California, Los Angeles}
\reportcodeurl{https://github.com/ProjectDMX/BigRabbit}

\begin{document}

\makereporttitle{\raisebox{-0.3em}{\includegraphics[height=1.5em]{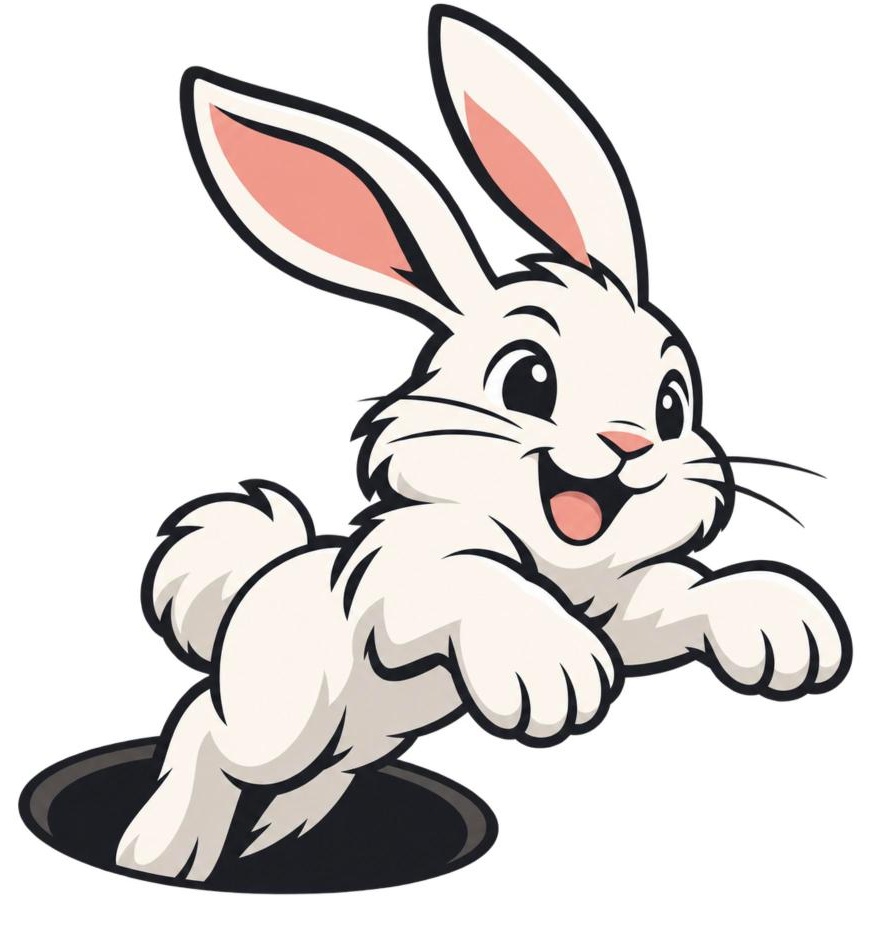}}\;\sysname: Concurrent Local MoE Serving with Dynamic Right-Sized Batching}

\makereportabstract{

\input{sections/abstract}}

\input{sections/introduction}

\input{sections/background}
\input{sections/overview}

\input{sections/performance_model}
\input{sections/online_algorithm}
\input{sections/design}

\input{sections/implementation}
\input{sections/evaluation}
\input{sections/discussion}

\input{sections/related_work}

\input{sections/conclusion}

\bibliographystyle{plainnat}
\bibliography{references}

\clearpage
\appendix
\input{sections/appendix_arxiv}

\end{document}

%% file: macros.tex
\newcommand{\sysname}{BigRabbit}
\newcommand{\sys}{\textsc{\sysname}\xspace}

\newtheoremstyle{compactplain}{3pt}{3pt}{\itshape}{}{\bfseries}{.}{.5em}{}
\newtheoremstyle{compactdef}{3pt}{3pt}{\normalfont}{}{\bfseries}{.}{.5em}{}
\theoremstyle{compactplain}
\newtheorem{theorem}{Theorem}
\newtheorem{lemma}{Lemma}
\newtheorem{proposition}{Proposition}

\theoremstyle{compactdef}
\newtheorem{model}{Model}

\newcommand{\Mem}{M}                  %
\newcommand{\conc}{k}                 %
\newcommand{\mass}{x}                 %
\newcommand{\wset}{U}                 %
\newcommand{\Ntok}{N_{\mathrm{tok}}}  %
\newcommand{\kopt}{k^{\star}}         %

%% file: theory/theory_macros.tex
\newcommand{\mmass}{\bar{\mass}}                     %
\newcommand{\xbar}{\langle\mass\rangle}             %
\newcommand{\xmin}{\mass_{\min}}                     %
\newcommand{\xmax}{\mass_{\max}}
\newcommand{\Ymax}{Y_{\max}}                         %
\newcommand{\Cmin}{C_{\min}}                         %
\newcommand{\Kcap}{K_{\mathrm{cap}}}                 %
\newcommand{\tPcie}{t_{\mathrm{P}}}                  %
\newcommand{\cPcie}{c_{\mathrm{P}}}                  %
\newcommand{\tCpu}{t_{\mathrm{C}}}                   %
\newcommand{\cCpu}{c_{\mathrm{C}}}                   %
\newcommand{\tFix}{t_{\mathrm{f}}}                   %
\newcommand{\sched}{\Gamma}                          %
\newcommand{\Sall}{\mathcal{S}}                      %
\newcommand{\Topt}{T_{\mathrm{opt}}}                 %
\newcommand{\Tpeak}{T_{\mathrm{peak}}}               %
\newcommand{\gstar}{g^{\star}}                       %
\newcommand{\glo}{\underline{g}}                     %
\newcommand{\gup}{\overline{g}}                      %
\newcommand{\epsmix}{\varepsilon_{\mathrm{mix}}}     %

\ifdefined\theorynoappendix
  \newcommand{\proofin}[1]{Proof: supplementary material.}
  \newcommand{\appref}[1]{the supplementary material}
\else
  \newcommand{\proofin}[1]{Proof: Appendix~\ref{#1}.}
  \newcommand{\appref}[1]{Appendix~\ref{#1}}
\fi

%% file: theory/theory_numbers.tex
\newcommand{\FitErrLo}{5.6}                 %
\newcommand{\FitErrHi}{11.7}
\newcommand{\FitErrMean}{7.5}               %

\newcommand{\OnlsS}{128}            %
\newcommand{\OnlsEps}{0.2}          %
\newcommand{\OnlsFlatPct}{1.7}      %
\newcommand{\OnlsPauseFixedMs}{67--70}   %
\newcommand{\OnlsPausePerKMs}{4.4--5.7}  %
\newcommand{\OnlsPauseShareMin}{0.1}     %
\newcommand{\OnlsPauseShareMax}{1.7}     %

%% file: sections/abstract.tex
Self-hosted mixture-of-experts (MoE) models on consumer GPUs increasingly serve concurrent users and parallel agents. Because their weights exceed GPU memory, local engines keep only an expert cache on the GPU, where it competes with request state for memory. Decode throughput therefore peaks at an interior batch size that shrinks as contexts grow, and existing engines miss it: serial execution forfeits up to 6.35$\times$ decode throughput, and datacenter-style continuous batching loses up to 1.86$\times$. We present \sys, an offloaded MoE serving engine that keeps the batch right-sized throughout serving. \sys rests on three ideas: (1) a performance model that predicts expert misses from only two workload parameters and provably has a unique optimal batch size; (2) an online learner that tracks this optimum, which we prove approximates an offline clairvoyant schedule without knowing future arrivals or output lengths; and (3) a CUDA virtual-memory pool that moves GPU memory between request state and the expert cache without copying, with surplus requests paused to host memory instead of recomputed. Across three consumer GPUs and MoE models from 35B to 320B parameters, \sys averages 1.4\% more decode time than an offline schedule that knows request lengths in advance, delivers up to 1.75$\times$ the decode throughput of Strata, the fastest open-source baseline, and completes a multi-agent build 1.13$\times$ faster than tuned Strata and up to 6.58$\times$ faster than other local engines.

%% file: sections/introduction.tex
\section{Introduction}
\label{sec:intro}

Growing privacy requirements and the need for frontier-level capabilities are driving organizations and developers to deploy large, open-weight mixture-of-experts (MoE) models locally on consumer- and workstation-grade hardware. Locally deployed agents perform complex, multi-step workflows, such as navigating proprietary codebases, running automated test suites, and processing sensitive client documents, which demand strong reasoning while keeping data on-premise. These deployments increasingly serve concurrent agentic workloads: small teams share local workstations, while coding agents spawn parallel subagents for concurrent tasks~\cite{geng2026effective,codex-subagents,claude-code-parallel-agents}.

\begin{figure}[t]
  \centering
  \begin{minipage}[b]{0.48\textwidth}
    \centering
    \includegraphics[trim=0 18pt 0 14pt,clip,width=\linewidth]{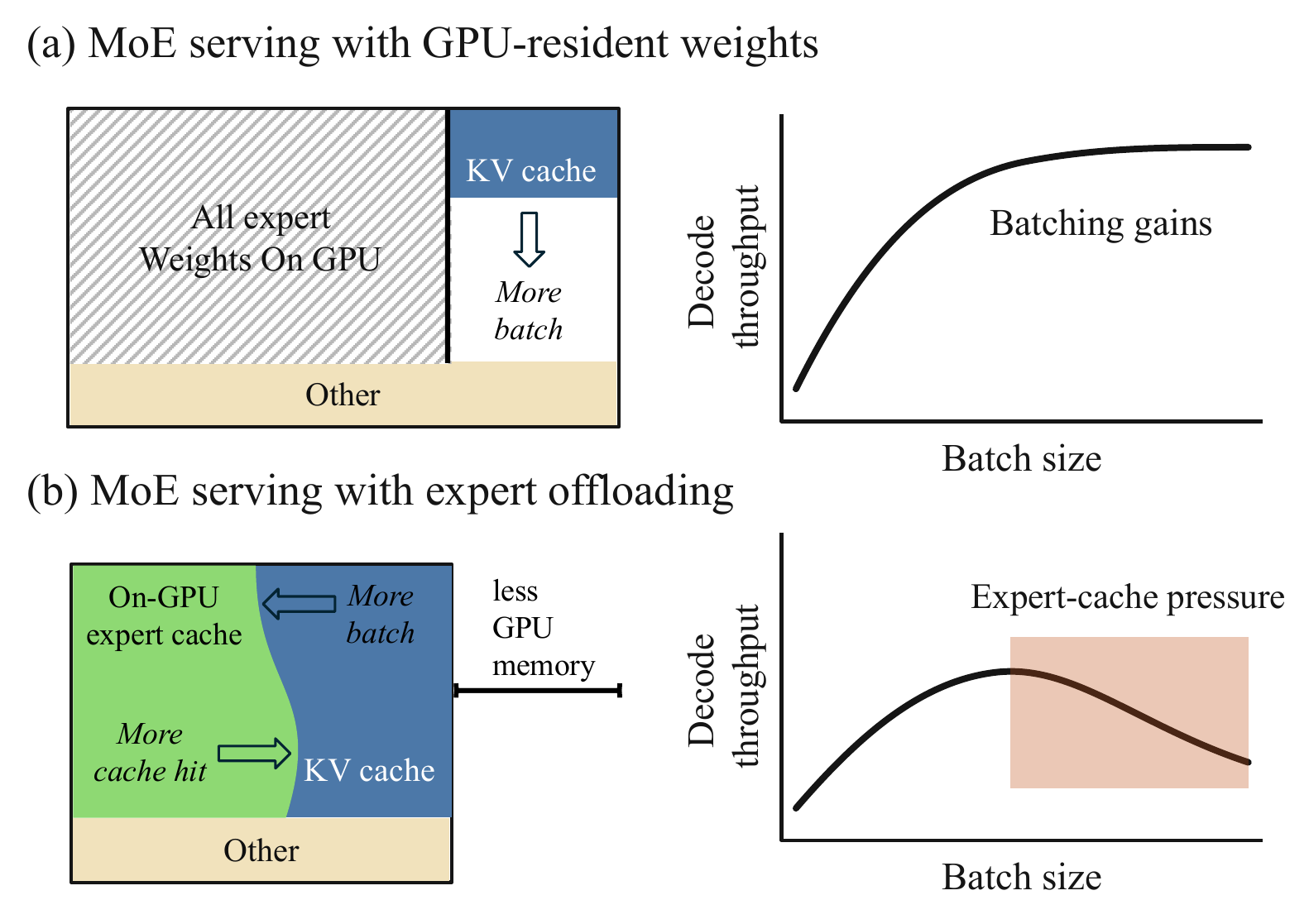}
  \end{minipage}\hfill
  \begin{minipage}[b]{0.48\textwidth}
    \centering
    \includegraphics[width=\linewidth]{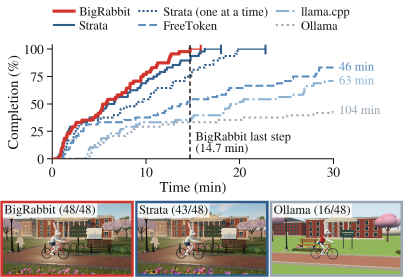}
  \end{minipage}
  \vspace{2pt}
  \begin{minipage}[t]{0.48\textwidth}
    \caption{\textbf{Expert offloading breaks MoE batching.} (a)~Throughput rises with batch size; (b)~KV caches evict experts, lowering throughput at large batches.}
    \label{fig:intro-opportunity}
  \end{minipage}\hfill
  \begin{minipage}[t]{0.48\textwidth}
    \caption{\textbf{\sys{} completes a multi-agent build faster than existing local engines} (RTX~5090, Qwen3.8-Flash-Next): build progress (top) and built scene (bottom).}
    \label{fig:eval-agents}
  \end{minipage}
\end{figure}

In this paper, we focus on serving these concurrent workloads on a workstation with consumer GPUs (e.g., NVIDIA RTX 4090/5090 and Pro series GPUs): as request contexts grow during decoding, the engine must decide how many requests to run together to maximize aggregate decode throughput.
At first glance, this may seem like a solved problem.
In the cloud, high-end GPUs keep all model weights resident, and load spikes are absorbed by scaling out across replicas~\cite{sun2024llumnix,zhang2025blitzscale}.
Since weights occupy a fixed footprint, the remaining GPU memory is free for request state, and continuous batching~\cite{yu2022orca,kwon2023pagedattention} maximizes throughput by admitting waiting requests at each decode step whenever memory is available.

Unfortunately, this playbook does not carry over to a local workstation for three reasons: (1) \textbf{Model weights do not fit.} When MoE weights exceed consumer GPU memory, local engines resort to expert offloading: complete weights reside in host memory, while the GPU caches only frequently reused experts (i.e., {\em expert cache})~\cite{wang2026tideway,zhang2026wisp}. (2) \textbf{Batching becomes a trade-off.} Every running request's KV cache now competes with the expert cache for the same GPU memory.
    Admitting one more request amortizes shared per-step work over more tokens, but shrinks the expert cache and induces more expert misses, each served by a far slower PCIe transfer or CPU execution.
    Decode throughput therefore peaks at an interior batch size (Figure~\ref{fig:intro-opportunity}).
    (3) \textbf{There is no scale-out escape hatch.}
    A workstation has no elastic pool of replicas to shed load to, so the engine must resolve this contention in place.

In essence, this revives the classic operating-systems problem of right-sizing the degree of multiprogramming to prevent thrashing~\cite{arpacidusseau2023ostep}: the engine must dynamically balance GPU memory between request state and the expert cache. This balance point moves as contexts grow and requests arrive and finish. Ideally, a local serving engine can approach optimal performance\footnote{We focus on decode throughput: prefill activates nearly every expert regardless of cache size and thus faces no such trade-off (\S\ref{sec:design-scheduler}); \S\ref{sec:discussion} discusses other objectives.} by always running a \emph{right-sized} batch: the batch size that maximizes decode throughput given the GPU memory that running requests currently hold.

State-of-the-art serving engines lack a principled method to choose the batch size~\cite{strata-batching,zheng2026multi}.
Popular local engines such as Strata~\cite{strata-batching}, llama.cpp~\cite{llamacpp-moecache}, and Ollama~\cite{ollama} default to serial execution, forfeiting 1.88--6.35$\times$ decode throughput (\S\ref{sec:eval-policies}).
No static setting suffices: the optimal batch size ranges from 19 to 40 on the same hardware, leaving a fixed batch size 1.32$\times$ slower (\S\ref{sec:eval-context}).
Datacenter continuous batching, as in vLLM~\cite{kwon2023pagedattention}, fares no better: it treats the expert cache as free memory, so each admission evicts experts and overshoots the optimum, losing up to 1.86$\times$ in throughput.

The root cause is the lack of a {\em performance model for expert offloading}. Prior LLM scheduling models~\cite{jaillet2025online,ao2025optimizing,feng2026competitive,pang2025dynamic} formulate batching under KV-cache budgets, but assume GPU-resident weights and omit weight-transfer costs. Conversely, cost models for MoE offloading either search batch sizes offline without modeling expert misses~\cite{cao2025moe,xu2025moe}, or treat concurrency as a fixed input~\cite{zhang2026wisp} and adjust GPU memory between experts and request state based on heuristics~\cite{fang2026rimuru,kim2026vamp}.

We present \sys, an offloaded MoE serving engine for concurrent workloads on consumer GPUs.
Rather than fixing a batch size or filling GPU memory greedily, \sys keeps the running batch right-sized throughout serving: it admits, pauses, and resumes requests to hold GPU memory at the throughput-maximizing balance between request state and the expert cache. Realizing \sys requires answering three key questions: 

\textbf{Q1: Where does the optimal batch size lie?} We answer this question with a performance model of decode step time as a function of batch size, to our knowledge the first for serving in which request state competes with the expert cache.
It needs no routing prediction: two workload parameters, expert popularity skew and within-request expert reuse, suffice to model expert misses.
Two insights follow.
First, adding a request amortizes the shared cost of a decode step over more tokens but takes GPU memory from the expert cache; we prove that per-token decode time therefore has a unique optimal batch size, which shrinks as contexts grow.
Second, and more surprisingly, the total memory that requests hold across all decoded tokens is the same under any schedule, so simply tracking the current optimum, without knowing future arrivals or output lengths, provably approximates an offline clairvoyant schedule.

\textbf{Q2: How can the optimal batch size be tracked online?}
Our model reduces tracking a moving optimum to learning just two workload parameters that are insensitive to context length.
\sys fits them from execution feedback while serving normally, then recomputes the optimal batch size directly from the model whenever request memory shifts.

\textbf{Q3: How can the batch be changed at runtime with low cost?}
\sys does so with two mechanisms.
A unified GPU memory pool brings OS-style virtual memory to GPU tensors via CUDA VMM: it remaps physical blocks between request state and the expert cache under fixed virtual addresses, without copying data, rewriting kernels, or recapturing CUDA graphs (\S\ref{sec:pool-lending}).
A lightweight scheduler pauses surplus requests into a host state tier instead of recomputing them; since admission order does not affect near-optimality, pausing the newest requests suffices (\S\ref{sec:design-scheduler}).

We evaluate \sys on the 125B-parameter Qwen3.8-Flash-Next~\cite{qwen38-flash-next} across three consumer GPUs and three quantization levels, and test generality on models from 35B (Qwen3.6-35B-A3B) to 320B parameters (GLM-5.3-Flash).
Its online schedule averages only 1.4\% more decode time than an offline LP schedule that knows request lengths in advance, and it delivers up to 1.75$\times$ the decode throughput of Strata~\cite{strata-batching}, a highly optimized open-source baseline, on coding-agent and long-reasoning workloads.
On a multi-agent 3D-scene build (Figure~\ref{fig:eval-agents}), it finishes in 15.9\,min, against 18.0\,min for tuned Strata and 46--104\,min (up to 6.58$\times$ slower) for FreeToken~\cite{freetoken-code}, llama.cpp~\cite{llamacpp-moecache}, and Ollama~\cite{ollama}.

In summary, we contribute (1) a principled performance model of offloaded MoE serving with a provably unique optimum that greedy tracking nearly attains (\S\ref{sec:model}); (2) an online learning algorithm that tracks this optimum (\S\ref{sec:design-learner}); and (3) the design and implementation of \sys (\S\ref{sec:infra}, \S\ref{sec:impl}).

%% file: sections/background.tex
\section{Background and Motivation}
\label{sec:background}

\begin{figure*}[t]
  \centering
  \includegraphics[width=0.98\textwidth]{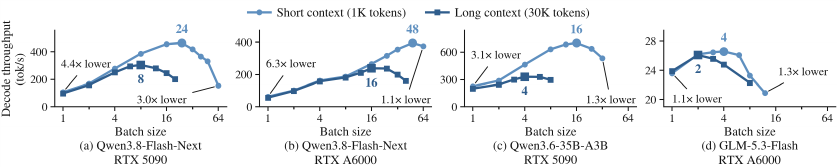}
  \caption{\textbf{Expert offloading creates a moving interior peak.} Across models and GPUs under (a, b) combined CPU--PCIe and (c, d) PCIe-only execution, optimal batch size spans 2--48, drops 2--4$\times$ at 30K context, and penalizes under- or over-batching by up to 6.3$\times$ and 3.0$\times$.}
  \label{fig:bg-throughput}
\end{figure*}
\subsection{GPU Memory in LLM Serving}
\label{sec:bg-memory}

LLM inference stores model weights and per-request state in device memory for higher serving throughput, alongside temporary activations and execution buffers. Model weights are shared across requests and occupy a fixed memory footprint for a given model and quantization. Per-request state consists primarily of the KV cache, which retains prior tokens' key and value projections for reuse during decoding. Under full attention, the KV cache footprint grows linearly with both the number of active requests and their context lengths. Recent hybrid architectures also include recurrent layers such as Gated DeltaNet~\cite{yang2025gated}, whose per-request state has a fixed size independent of context length. When all weights fit in GPU memory, they consume a fixed share of capacity, and the remaining space bounds how much request state the GPU can hold. Datacenter engines therefore batch as many concurrent requests as this remaining memory allows, amortizing shared step costs to maximize GPU utilization~\cite{yu2022orca,kwon2023pagedattention}. In local serving, however, frontier models often exceed device memory altogether and must be served by offloading weights to host memory.

\subsection{MoE Serving and Expert Offloading}
\label{sec:bg-offload}

Mixture-of-experts models make such local offloading practical by replacing dense feed-forward layers with sparse expert networks, where a router activates only a small subset of experts per token. For example, Qwen3.8-Flash-Next has 48 MoE layers with 512 experts per layer, routing each token to 10 experts and activating only 6B of its 125B parameters~\cite{qwen38-flash-next}. Because each token touches only a small fraction of the weights, local MoE serving engines keep full expert weights in host memory or storage and maintain an on-GPU expert cache rather than streaming entire layers~\cite{yang2026freetoken,llamacpp-moecache,zhang2026efficient,yang2026zipmoe}. Cached experts execute directly on the GPU; on a cache miss, the engine either fetches the missing expert over PCIe~\cite{llamacpp-moecache,yang2026freetoken} or executes it on the CPU~\cite{chen2025ktransformers,wang2026achieving,yang2026freetoken}. Because PCIe and CPU memory bandwidth are far lower than GPU memory bandwidth, serving misses dominates decode step time, making expert-cache capacity the primary determinant of decode throughput.

\subsection{Why Offloading Breaks LLM Batching}
\label{sec:bg-concurrency}

\emph{Offloading changes what spare GPU memory means.}
In datacenter serving, memory left over after request state sits idle, so filling it with more requests is almost always the right call.
Under expert offloading, that same memory holds cached experts, and admitting a request is no longer free.
\textbf{The request in fact costs twice}: its tokens activate additional experts, while its state takes away the very memory that would cache them (Figure~\ref{fig:intro-opportunity}b).
Since batching still amortizes shared per-step work, throughput first rises with batch size and then falls.

Our measurements on real testbeds bear this out (Figure~\ref{fig:bg-throughput}).
Decode throughput \textbf{peaks at an interior batch size}, anywhere from 2 to 48 depending on the model and GPU.
\textbf{Missing the peak is costly in either direction}: under-batching loses up to 6.3$\times$ to underutilization, and over-batching loses up to 3.0$\times$ to cache thrashing.
Nor does the peak stay put: as contexts lengthen from 1K to 30K tokens, growing request state squeezes the expert cache and cuts the optimal batch size by 2--4$\times$.

Local serving workloads easily exceed this moving peak.
When a small team shares one workstation~\cite{bhide2026whileone,ulea2026hermes,abelsoft-openclaw} and coding sessions fan out parallel subagents~\cite{geng2026effective,codex-subagents,claude-code-parallel-agents}, the number of requests ready at once is well above the optimal batch size.
Yet existing local engines have no principled runtime policy for how many of them to admit.
Strata defaults to serial serving after observing an 11\%--24\% throughput drop under parallel execution~\cite{strata-batching}, while the concurrent modes of other engines rely on static slot limits with max-context reservation~\cite{llamacpp-moecache,ollama,freetoken-code}.
Recent offloading systems recognize that memory allocation must adapt as contexts grow~\cite{fang2026rimuru,yang2026freetoken} and that shared GPU memory needs admission control~\cite{wang2026tideway}, but none determines the optimal runtime concurrency.

\smallskip\noindent\textbf{Takeaway.} \emph{Running too few requests underutilizes the GPU, running too many thrashes the expert cache, and any static batch setting breaks as contexts grow.}

%% file: sections/overview.tex
\section{\sys Overview}
\label{sec:overview}

\begin{figure}[t]
  \centering
  \includegraphics[trim=0 11pt 0 0,clip,width=0.56\textwidth]{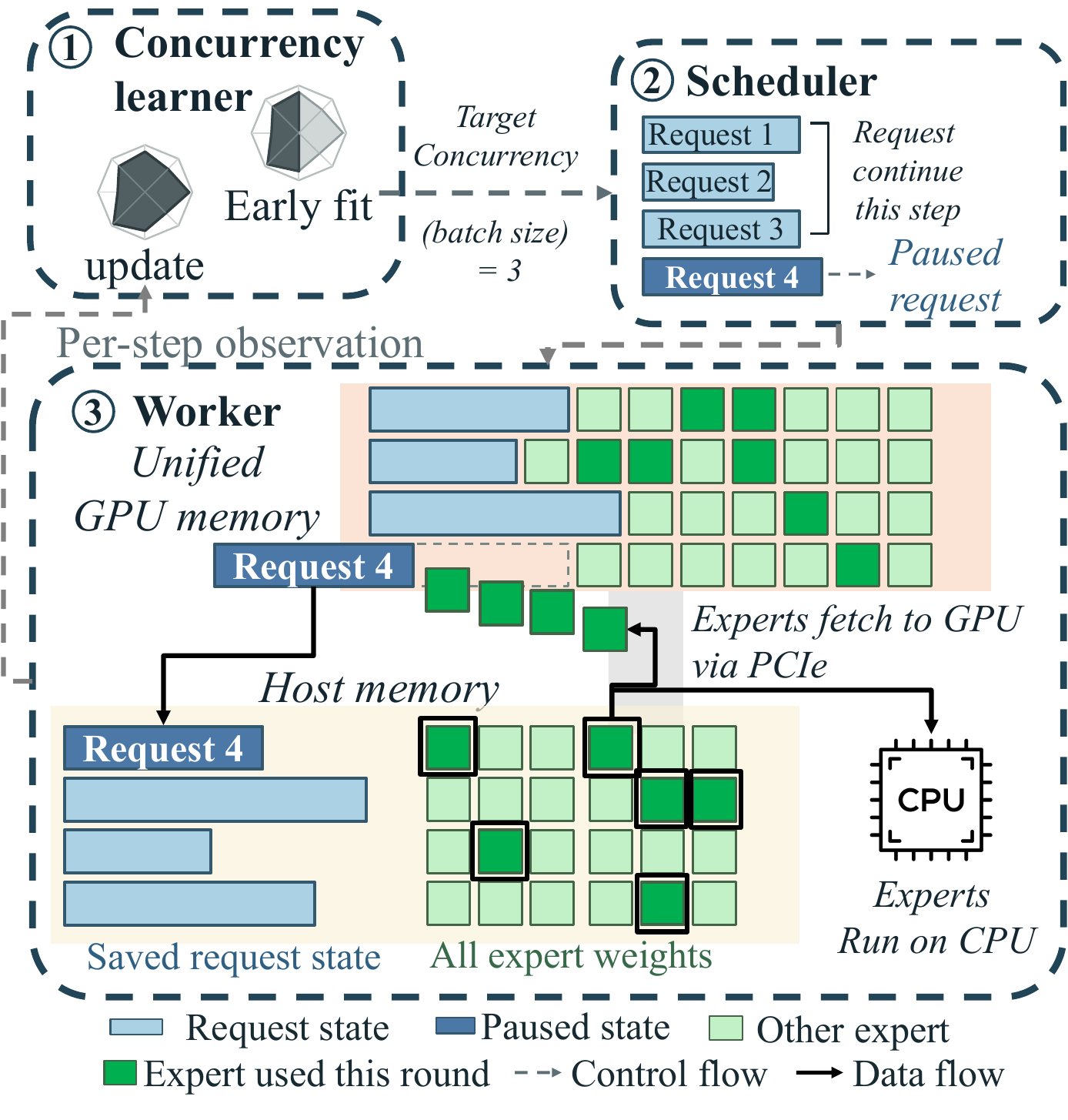}
  \caption{\textbf{\sys architecture.} In this example, the target batch size falls from four to three: the scheduler pauses Request 4, and its GPU memory is lent to the expert cache.}
  \label{fig:design-overview}
\end{figure}

\sys maximizes the decode throughput of offloaded MoE serving by keeping the running batch right-sized as the memory held by active requests changes.
It does so with a closed control loop of three components (Figure~\ref{fig:design-overview}): a \emph{concurrency learner} that sets the target batch size, a \emph{scheduler} that enforces it, and a \emph{worker} that executes each batch and manages memory.

\smallskip\noindent\textbf{Workflow.}
Requests wait in a queue.
\textcircled{\scriptsize 1} Once per round of decode steps, the learner uses the performance model (\S\ref{sec:model}) and the worker's reports to update the target batch size.
\textcircled{\scriptsize 2} Before each decode step, the scheduler compares the running batch with this target.
If the batch is too small, it resumes paused requests and then admits queued ones%
; if it is too large, it pauses the most recently admitted requests.
\textcircled{\scriptsize 3} The worker executes the step and reports its batch size, cache capacity, and miss count.
It keeps all expert weights in host memory and shares one GPU memory pool between request state and the expert cache: a missing expert is fetched over PCIe or run on the CPU, and a paused request's state moves to a host state tier, freeing its GPU memory for the expert cache.

This loop is only as good as the target it computes and the cost of enforcing that target.
Realizing it therefore raises three challenges, which the next three sections address in turn.

\smallskip\noindent\textbf{Challenge 1: Finding an optimum that depends on unpredictable routing.}
An offline sweep cannot find the best batch size: it depends on which experts future tokens activate and moves as contexts grow.
Our insight is that the engine need not predict routing: two workload parameters, expert popularity skew and within-request reuse, determine expected misses and yield a step-time model with a unique optimal batch size (\S\ref{sec:model}).

\smallskip\noindent\textbf{Challenge 2: Tracking the optimal batch size online without sacrificing throughput.}
The optimal batch size is unknown beforehand and shifts as contexts grow.
We recognize that these shifts follow observable request memory, while the two unknown workload parameters are insensitive to context length.
Refining them online with cheap probing of adjacent batch sizes keeps \sys near peak throughput at negligible overhead (\S\ref{sec:design-learner}).

\smallskip\noindent\textbf{Challenge 3: Changing the batch without paying for it.}
Each batch change moves GPU memory between request state and the expert cache.
Static partitions strand memory, 
and evicting a request discards its context.
\sys instead remaps physical GPU blocks under fixed virtual addresses and parks paused requests in host memory (\S\ref{sec:infra}).

%% file: sections/performance_model.tex
\section{Performance Model and Optimal Batch Size}
\label{sec:model}

\noindent\textbf{Goal.} We seek the batch size that maximizes decode throughput when request state and the expert cache share GPU memory.
Modeling the decode step time as a function of the batch size $\conc$ yields three results:
\begin{packeditemize}
    \item \textbf{Two parameters predict misses (\S\ref{sec:model-step}--\S\ref{sec:model-laws}).} Routing is unpredictable, but expert popularity skew ($\alpha$) and within-request reuse ($\beta$) determine the expected misses of an LRU expert cache.
    \item \textbf{The optimum is unique and moves predictably (\S\ref{sec:model-peak}, Theorem~\ref{thm:peak}).} A larger batch amortizes the shared step cost but shrinks the expert cache, so per-token decode time has a single minimum, the \emph{concurrency peak}, which falls as contexts grow.
    \item \textbf{Following the peak needs no lookahead (\S\ref{sec:model-follow}, Theorem~\ref{thm:follow}).} Total request memory across all decoded tokens is the same under every schedule, so for long jobs, keeping each step at its peak stays within a mixing gap of 0.06--0.90\% of an offline schedule that knows all request lengths.
\end{packeditemize}
Online control thus reduces to learning $(\alpha,\beta)$ (\S\ref{sec:design-learner}).

Throughout, we call the batch size $\conc$ the \emph{concurrency}, the number of requests that decode one token each in a step, and memory is counted in slots, one slot holding one expert. Our formal derivations and proofs are in Appendices~\ref{app:model}--\ref{app:follow}.

\subsection{The Step Time Model}
\label{sec:model-step}

Our first goal is to express the time of one decode step as a function of the batch size.
In each decode step, $\conc$ running requests advance by one token through every layer: running attention and dense projections, routing tokens to experts, serving uncached experts from host memory, and executing the experts. Following prior MoE performance models~\cite{cao2025moe,zhu2025megascale,zhang2025janus}, we decompose one step's time $T_{\mathrm{step}}$ into three stages, each scaling with batch size $\conc$ as follows:
\begin{packeditemize}
\item \emph{Non-expert work} ($T_{\mathrm{non\text{-}expert}}$) combines a fixed per-step cost (kernel launches and shared dense weights) with a per-request cost linear in $\conc$ (request-state reads and token sampling)~\cite{cao2025moe,zhu2025megascale}.
\item \emph{Expert execution} ($T_{\mathrm{expert,exec}}$) runs the step's experts from GPU memory. We assume that, at the small batches of local serving, GPU expert execution is memory-bandwidth bound~\cite{zhang2025janus}, so reading an expert's weights takes roughly a fixed time $d$ shared by all tokens routed to it. This stage therefore contributes a cost $d\,D$ proportional to the number of \emph{distinct} activated experts $D$, counted across all layers, plus small fixed launch and per-request overheads.
\item \emph{Cache-miss overhead} ($T_{\mathrm{miss}}$) is the extra step time spent serving, from host memory, the $X$ activated experts that are missing from the GPU cache, also counted across all layers. Across layers, it adds a fixed per-layer dispatch overhead plus a \emph{miss penalty} $\pi$ per missed expert.
\end{packeditemize}

Each stage contributes a fixed per-step overhead, and the first two contribute linear per-request costs. Grouping like terms across stages, summing all fixed overheads into $t_0$ and all per-request costs into $c\,\conc$, gives
\begin{equation}
\label{eq:step-realized}
T_{\mathrm{step}} = \underbrace{t_0}_{\text{fixed}} + \underbrace{c\,\conc}_{\text{per request}} + \underbrace{d\,D(\conc)}_{\text{per expert}} + \underbrace{\pi\,X(\conc,C)}_{\text{misses}} .
\end{equation}
Here $C$ is the expert-cache capacity. Both $D$ and $X$ grow with the batch size $\conc$, and $X$ also grows as $C$ shrinks (\S\ref{sec:model-laws}).
The term $t_0 + d\,D$ is the \emph{shared step cost}: requests in the batch share both fixed launches and the weights of experts they activate in common, so per decoded token this cost falls as the batch grows, whereas the per-token miss cost $\pi\,X/\conc$ rises.
\S\ref{sec:model-peak} resolves this trade-off.

\smallskip\noindent\textbf{Miss penalty.}
The machine constants $t_0$, $c$, $d$, and $\pi$ can be calibrated once per hardware platform.
The miss penalty $\pi$ depends on how misses are served.
Under \emph{pure PCIe}, every missed expert is fetched over PCIe at $\tPcie$ per expert, so $\pi=\tPcie$.
Under \emph{combined CPU--PCIe execution}, missed experts are split between CPU compute (at $\tCpu$ per expert) and PCIe transfer so that both finish together, and their service rates add:
\begin{equation}
\label{eq:price}
\frac{1}{\pi}=\frac{1}{\tPcie}+\frac{1}{\tCpu}.
\end{equation}

With the hardware constants calibrated, predicting $T_{\mathrm{step}}$ from Eq.~\eqref{eq:step-realized} reduces to determining the two remaining unknowns: the distinct expert count $D$ and the cache-miss count $X$, which depend on token-to-expert routing and, for $X$, the GPU cache capacity $C$.

\subsection{The Expert Cache Miss Model}
\label{sec:model-laws}

Our goal here is to predict the two unknowns left by \S\ref{sec:model-step}, the distinct experts $D$ and the misses $X$ of a decode step, without knowing which experts future tokens will use.

\smallskip\noindent\textbf{Default expert cache policy.}
We assume that the expert cache evicts in least-recently-used (LRU) order, the policy that the latest serving engines, such as FreeToken and llama.cpp, implement, and that the cache is in a steady state, having settled after the last batch change.
Only $X$ depends on this policy; another would need its own miss law in place of Eq.~\eqref{eq:lru-x}.

Under LRU, a known sequence of expert accesses would determine $D$ and $X$ exactly, but each token's experts are selected on the fly by learned gating networks, so future routing cannot be predicted.
As previewed, the model does not need the sequence, only its statistics: how unevenly experts are used, and how much a request reuses its own experts.
Given these, an LRU cache behaves like a sliding window over the most recent decode steps, and a step misses exactly the experts it activates outside that window.

We formalize this in four steps.
\textbf{(1)} MoE experts are not equally popular~\cite{huang2024toward,li2023lina}: as in the independent reference model~\cite{aho1971principles,fagin1977asymptotic}, each of the model's $W$ experts (over all layers) has its own activation rate per token, with mean $\rho$, approximately the fraction of experts that a token activates.
\textbf{(2)} We approximate these rates with a Gamma distribution of shape $\alpha>0$~\cite{fisher1943relation,efron1976estimating}; a smaller $\alpha$ means more skew.
\textbf{(3)} Consecutive tokens of one request reuse experts more than tokens of different requests. Following the working-set model~\cite{denning1972properties}, $T$ consecutive steps of one request act like $T^{\beta}$ independent tokens ($\beta\in(0,1)$); a smaller $\beta$ means stronger reuse.
\textbf{(4)} Following Che's approximation~\cite{che2002hierarchical}, the LRU cache holds the experts used in the most recent steps, and a step misses any activated expert beyond them.

Steps (1)--(3) give the \emph{working set} $\wset(\conc,T)=W[1-(1+\rho\,\conc\,T^{\beta}/\alpha)^{-\alpha}]$, the expected number of distinct experts that $\conc$ requests activate in $T$ consecutive decode steps (Appendix~\ref{app:miss-law}). Under light load, nearly every activation hits a new expert and $\wset$ grows as $\rho W\,\conc\,T^{\beta}$; under heavy load, it saturates at $W$. Only $\alpha$ and $\beta$ depend on the workload and are fitted online (\S\ref{sec:online-theory}); more skew or stronger reuse increases overlap across tokens and shrinks $\wset$.

\begin{model}[Expert misses]
\label{model:miss}
Under steps (1)--(4), an LRU cache of $C$ slots holds the experts activated during the most recent $T_C$ steps, where the \emph{cache window} $T_C$ satisfies
\begin{equation}
\label{eq:window}
\wset(\conc,T_C)=C .
\end{equation}
A decode step activates $D(\conc)=\wset(\conc,1)$ distinct experts in expectation and misses those outside the window, giving expected misses
\begin{equation}
\label{eq:lru-x}
X(\conc,C)=\wset(\conc,T_C+1)-C .
\end{equation}
\end{model}

Here $\wset(\conc,T_C+1)$ counts the distinct experts touched over the last $T_C$ steps and the current step; subtracting the $C$ cached experts leaves those the current step must serve from host memory. A larger batch $\conc$ or a smaller cache $C$ shortens the window $T_C$ and thus raises misses. Across eight recorded-route workloads spanning Qwen3.8-Flash-Next and Qwen3-Next (chat and coding-agent traces), fitting the two parameters on half of each workload's requests yields a cross-validated error of \FitErrLo--\FitErrHi\% (mean \FitErrMean\%) in predicted misses against per-step LRU replay. With $D$ and $X$ in hand, Eq.~\eqref{eq:step-realized} gives the step time for any batch size and cache capacity, which \S\ref{sec:model-peak} now optimizes.

\begin{figure}[t]
\centering
\includegraphics[width=0.94\textwidth]{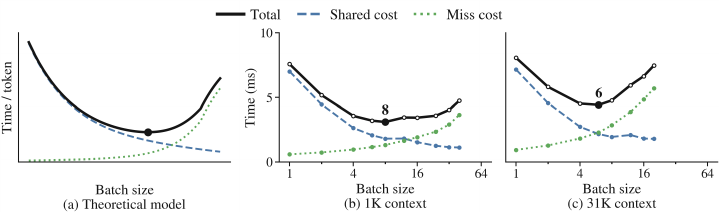}
\caption{\textbf{Time per decoded token vs. batch size.} (a) The model of Theorem~\ref{thm:peak}: the total is the sum of the shared step time per token, which falls as the batch grows, and the cache-miss time per token, which rises; its minimum is the concurrency peak. (b)--(c) Measured on a real machine (RTX~5090, UD-IQ2\_XS), the time per token follows the model. 
}
\label{fig:peak}
\end{figure}

\subsection{The Concurrency Peak}
\label{sec:model-peak}

Our goal is to find the batch size that maximizes decode throughput and to show that it is unique.
Since each decode step yields one token per running request, this is the batch size $\conc$ that minimizes the expected decode time per token. Let $\Mem$ be the GPU memory shared by request state and the expert cache, and $\mmass$ the mean memory held per running request, which grows with context length; the expert cache is then left with $C=\Mem-\conc\mmass$ slots.

\begin{model}[Per-token decode time]
\label{model:step}
Substituting $D(\conc)$ and $X(\conc,C)$ from Model~\ref{model:miss} into Eq.~\eqref{eq:step-realized} with $C=\Mem-\conc\mmass$ gives the expected decode time per token $g(\conc;\mmass) = T_{\mathrm{step}}(\conc,\Mem-\conc\mmass)/\conc$:
\begin{equation}
\label{eq:pk-g}
g(\conc;\mmass)=\underbrace{\frac{t_0 + d\,D(\conc)}{\conc}}_{\substack{\text{shared step cost}\\\text{(decreasing)}}} + \underbrace{\vphantom{\frac{t_0}{\conc}}c}_{\text{per request}} + \underbrace{\frac{\pi\,X(\conc,\Mem-\conc\mmass)}{\conc}}_{\substack{\text{cache-miss cost}\\\text{(increasing)}}} .
\end{equation}
\end{model}

The batch size we seek minimizes $g(\conc;\mmass)$ (Figure~\ref{fig:peak}a).

\textbf{Intuition:} These opposing trends yield a single minimum whenever the fixed step overhead $t_0$ is large enough.
The condition is needed because the two parts of the shared step cost fall differently.
The expert part, $d\,D(\conc)/\conc$, falls slowly at small batches, where requests rarely share an expert, and can fall more slowly than the cache-miss cost rises; if it dominated, $g$ could rise at small batches and fall again once requests share more, giving more than one trough.
The fixed part, $t_0/\conc$, falls steeply at small batches, so a large enough $t_0$ keeps $g$ decreasing there until misses outweigh the savings for good.
We state this requirement as $t_0\ge d\,D_{\min}$, where the threshold $D_{\min}$ is a number of expert reads that depends only on the model size and the two workload parameters.

For the analysis, we treat $\conc$ as continuous and use the continuum form of Model~\ref{model:miss} (Appendix~\ref{app:peak}); the best integer batch size is adjacent to the continuous minimum.

\begin{theorem}[Existence and uniqueness of the concurrency peak]
\label{thm:peak}
Under Model~\ref{model:step} with the continuum form of Model~\ref{model:miss}, if $t_0\ge d\,D_{\min}$, the per-token decode time $g(\conc;\mmass)$ is strictly unimodal in $\conc$ on $(0,\Mem/\mmass)$ with a unique minimum $\kopt(\mmass)$, the \emph{concurrency peak}, at which decode throughput is highest. Moreover, $\kopt(\mmass)$ strictly decreases as $\mmass$ grows.
\end{theorem}

On our recorded workloads on the RTX~A6000, the measured $t_0$ is at least 10 times $d\,D_{\min}$ (at most 1.1\,ms vs.\ $t_0=11.3$\,ms). The closed form of $D_{\min}$ and the full proof of Theorem~\ref{thm:peak} are in Appendix~\ref{app:peak}.

Because $\kopt(\mmass)$ strictly decreases as $\mmass$ grows, the peak shifts
during serving: it rises when a request with less memory than the batch mean
enters and falls as running contexts lengthen (Figure~\ref{fig:peak}b--c).

\subsection{Following the Concurrency Peak}
\label{sec:model-follow}

Theorem~\ref{thm:peak} gives the best batch size for a single decode step. Our goal here is to show that this is all a scheduler needs: holding every step at its peak, with no planning ahead, is near-optimal for the whole workload. Consider a long job of $N$ bounded-length requests. Let $\Tpeak$ be the total decode time of any schedule that keeps every step at its peak, and $\Topt$ that of the best offline schedule, which knows all request lengths in advance (but not expert routing) and may admit, pause, and resume requests in any order. Let $\gstar(\mmass)=\min_{\conc}g(\conc;\mmass)$ be the per-token cost at the peak.

\begin{theorem}[Near-optimality of peak following]
\label{thm:follow}
For any $\delta>0$ and $N$ sufficiently large,
\begin{equation}
\label{eq:follow}
\frac{\Tpeak}{\Topt}\le1+\epsmix+\delta,
\qquad
\epsmix=\frac{\gup(\xbar)}{\glo(\xbar)}-1,
\end{equation}
where $\xbar$ is the token-weighted mean request memory across the job's $\Ntok$ decoded tokens, and $\glo$ and $\gup$ are the lower convex and upper concave envelopes of $\gstar$ on the job's request-memory range $[\xmin,\xmax]$.
\end{theorem}

The intuition is a conservation law: each decoded token holds its request's memory whichever step decodes it, so the total request memory over all decoded tokens is the same for every schedule, and a schedule can only choose which requests decode together. If $\gstar$ were linear, every peak-following schedule would therefore take the same time, and none could finish faster. An offline schedule can gain only from the curvature of $\gstar$, which the \emph{mixing gap} $\epsmix$ measures; it is at most $\gstar(\xmax)/\gstar(\xmin)-1$. Across our workloads and hardware setups, $\epsmix$ ranges from 0.06\% to 0.90\%, and online peak following averages only 1.4\% more total decoding time than the offline routing-unknown LP schedule (\S\ref{sec:eval-policies}).

Following the peak is thus near-optimal regardless of admission order, even for a first-come, first-served scheduler with no knowledge of future arrivals or output lengths. \sys's concurrency learner (\S\ref{sec:online-theory}) therefore needs only to learn the two workload parameters and track $\kopt(\mmass)$.

%% file: sections/online_algorithm.tex
\section{Online Concurrency Control Algorithm}
\label{sec:design-learner}
\label{sec:design-online-alg}
\label{sec:online-theory}

Theorem~\ref{thm:follow} shows that keeping each decode step at its current peak $\kopt(\mmass)$ suffices for near-optimal whole-job throughput, without knowing future arrivals or output lengths. In practice, however, $\kopt(\mmass)$ shifts continuously as running contexts grow or finish. 
Our performance model (\S\ref{sec:model}) reduces tracking this moving peak to learning just two parameters. Hardware constants $(t_0,c,d,\pi)$ are calibrated once per platform, and the running requests' mean memory $\mmass$ (hence cache capacity $C=\Mem-\conc\mmass$) is observed at every step. Only the two workload parameters $(\alpha,\beta)$ of Model~\ref{model:miss} must be learned online, and they are insensitive to context length. Once the concurrency learner fits $(\alpha,\beta)$ from execution feedback, it recomputes the target batch size directly from Eq.~\eqref{eq:pk-g} each round as $\mmass$ shifts, without re-learning or re-searching from scratch.

\smallskip\noindent\textbf{Round-based observations.}
After each decode step, the worker reports the batch size $\conc$, cache capacity $C$, and miss count $X$.
The learner updates the target concurrency $\hat{\conc}$ only after each \emph{round} of $S$ steady decode steps ($S=\OnlsS$ by default), excluding initial cache warm-up and decode steps right after a batch change when the cache is not yet steady.
Updating once per round instead of every step averages out per-step routing noise, avoids frequent pauses and resumes, and keeps parameter fitting off the decode path.
At round end, the learner averages the round's cache capacity $\bar{C}$ and misses $\bar{X}$ into a round summary $(\conc,\bar{C},\bar{X})$ and merges it into one step-weighted summary per measured batch size.

\smallskip\noindent\textbf{Initialize and follow.}
The learner runs in two phases (Algorithm~\ref{alg:learner}, where shaded lines compute the target analytically).

In \emph{Phase 1 (Initialization)}, the learner serves the first $m\ge 2$ steady rounds at well-separated feasible batch sizes that leave room for the expert cache. For example, they can be chosen via simple geometric or arithmetic spacing (Appendix~\ref{app:learner-spec}).

In \emph{Phase 2 (Follow)}, after each steady round the learner updates the summary for $\conc$ and refits $(\hat{\alpha},\hat{\beta})$ by minimizing the step-weighted squared log-error between Model~\ref{model:miss} and observed mean misses.
Using the current mean request memory $\mmass$, it evaluates $\hat{g}$ via Eq.~\eqref{eq:pk-g} and selects the optimal feasible batch size $\hat{\conc}$, lowering concurrency as contexts grow (Theorem~\ref{thm:peak}).
Two safeguards keep the fit accurate.
\emph{Bounded stepping} restricts $\hat{\conc}$ to at most one batch size outside the measured range $[\conc_{\min},\conc_{\max}]$ to prevent uncalibrated extrapolation.
\emph{$\varepsilon$-probing} runs an adjacent batch size $\hat{\conc}\pm 1$ with probability $\varepsilon$, keeping observations on both sides of the peak instead of piling every round onto a single batch size.

\begin{algorithm}[t]
\caption{Online concurrency learner.}
\label{alg:learner}
\small\raggedright
\definecolor{algshadecolor}{rgb}{0.93,0.94,1}%
\iflatexml\newcommand{\algshade}[1]{\colorbox{algshadecolor}{#1}}%
\else\newcommand{\algshade}[1]{\smash{\rlap{\hspace{-\algorithmicindent}\color{algshadecolor}\rule[-2.8pt]{\linewidth}{11.8pt}}}#1}\fi
\noindent\textbf{Parameters:} constants $(t_0,c,d,\pi)$; pool $\Mem$; round length $S$; init rounds $m$; probe rate $\varepsilon$.\\
\noindent\textbf{Input:} after each steady round, batch size $\conc$, mean cache capacity $\bar{C}$, mean misses $\bar{X}$, and running mean request memory $\mmass$.\\
\noindent\textbf{Output:} target batch size $\hat{\conc}$ for the next round.
\vspace{2pt}
\begin{algorithmic}[1]
\Procedure{Initialize}{} \Comment{targets of first $m$ rounds}
    \State Choose $m$ well-separated feasible batches $(\conc_1,\dots,\conc_m)$
    \State \textbf{return} $(\conc_1,\dots,\conc_m)$ \Comment{details in App.~\ref{app:learner-spec}}
\EndProcedure
\vspace{2pt}
\Procedure{Follow}{$\conc,\bar{C},\bar{X},\mmass$} \Comment{from the $m$-th round on}
    \State Update summary for $\conc$ with $(\bar{C},\bar{X})$
    \State \algshade{Fit $(\hat{\alpha},\hat{\beta})$ to summaries} \Comment{Model~\ref{model:miss}, log-miss fit}
    \State \algshade{$\hat{\conc} \gets \arg\min_{\conc'}\hat{g}(\conc';\mmass)$ in $[\conc_{\min}-1,\conc_{\max}+1]$} \Comment{Eq.~\eqref{eq:pk-g}}
    \State \textbf{with probability} $\varepsilon$: $\hat{\conc} \gets$ feasible neighbor in $\{\hat{\conc}-1,\hat{\conc}+1\}$
    \State \textbf{return} $\hat{\conc}$
\EndProcedure
\end{algorithmic}
\end{algorithm}

\smallskip\noindent\textbf{Why the learner tracks the peak at low cost.}
Three properties from \S\ref{sec:model} make this lightweight learner effective (Appendix~\ref{app:learner-spec}).
First, it estimates only two workload parameters, which stay fixed while the workload distribution is stationary, and observations accumulate across rounds.
Second, because the fitted cost $\hat{g}(\conc;\mmass)$ is unimodal (Theorem~\ref{thm:peak}), its minimum is the only batch size where the learner can settle, matching the true peak $\kopt(\mmass)$ to the extent that the fit is accurate.
Third, like any smooth curve near its minimum, $g(\conc;\mmass)$ has a \emph{flat trough}: batch sizes next to $\kopt(\mmass)$ incur almost the same per-token cost, keeping both $\pm 1$ probes and minor fitting errors cheap. Probing at $\kopt\pm 1$ with probability $\varepsilon$ adds only $\varepsilon$ times the mean excess cost of those two neighbors; on the RTX~A6000, measured per-token times from $\kopt-1$ to $\kopt+2$ stay within \OnlsFlatPct\% of the optimum, so $\varepsilon=\OnlsEps$ adds at most 0.34\% overhead on average.

%% file: sections/design.tex
\section{Unified Memory Management and Request Scheduling}
\label{sec:infra}

The learner (\S\ref{sec:design-learner}) sets a target batch size $\hat{\conc}$, but that target yields throughput only if two things hold: the expert cache receives all the memory that requests do not use, as \S\ref{sec:model} assumes, and changing the batch is cheap. A unified GPU memory pool provides the first (\S\ref{sec:pool-lending}), and a scheduler backed by a host state tier provides the second (\S\ref{sec:design-scheduler}).

\subsection{Unified GPU Memory Pool}
\label{sec:pool-lending}

\sys manages the expert cache and request state inside a single GPU memory pool, in which running requests occupy only the memory their current contexts need and the rest is lent to the expert cache. Built on CUDA virtual memory management (VMM)~\cite{nvidia-cuda-vmm}, \sys applies the OS virtual-memory abstraction to GPU tensors: it keeps each tensor's virtual address and layout fixed while dynamically reassigning the underlying physical memory between the expert cache and request state.

\label{sec:pool-structure}

\begin{figure}[t]
  \centering
  \includegraphics[trim=0 19pt 0 13pt,clip,width=0.80\textwidth]{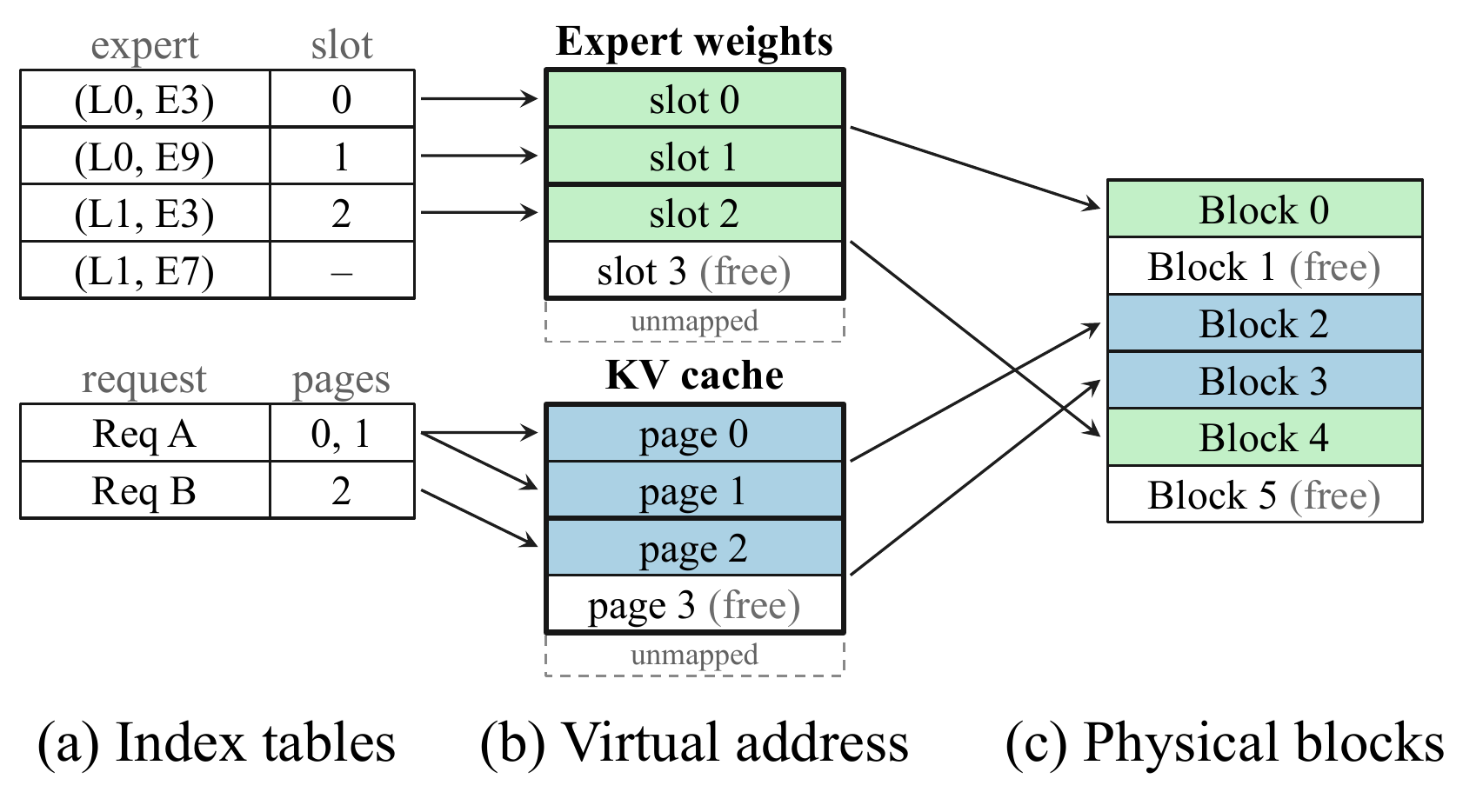}
  \caption{\textbf{Unified memory pool.} (a) Index tables locate slots and KV pages; (b) fixed virtual ranges map dynamically to (c) shared physical blocks.}
  \label{fig:pool-structure}
\end{figure}

\smallskip\noindent\textbf{Structure.}
\sys organizes GPU memory management into three layers: engine index tables, per-tensor virtual address ranges, and shared physical blocks (Figure~\ref{fig:pool-structure}).

At initialization, \sys allocates the pool's entire GPU memory budget as equal-sized physical blocks matching the device's minimum VMM allocation granularity (e.g., 2\,MiB on the RTX~A6000; Figure~\ref{fig:pool-structure}c), so blocks can be redistributed during serving without driver-level allocations or frees. In parallel, each tensor reserves a separate contiguous virtual address range sized for its maximum capacity (Figure~\ref{fig:pool-structure}b). Because address reservation consumes no physical memory, components do not need to split the GPU memory budget in advance.

Above the virtual address ranges, engine index tables locate the logical units accessed by GPU kernels (Figure~\ref{fig:pool-structure}a): an expert table maps each expert to its cache slot (holding one expert's weights) or marks it absent, while each request's KV page table lists the fixed-token pages holding its keys and values, as in PagedAttention~\cite{kwon2023pagedattention}. Recurrent layers such as Gated DeltaNet~\cite{yang2025gated} follow the same layout, pairing reserved state-tensor address ranges with a request-to-slot table for each request's fixed-size state.

To coordinate sharing across tensors, the pool tracks which physical block backs each block-sized virtual region and counts how many logical units occupy it. Because a unit may span multiple blocks or share a block with other units, a block becomes free for reassignment once all units mapped to it are released. Transferring capacity from the expert cache to the KV cache then requires only unmapping a reclaimed block from an expert tensor and mapping it into a KV tensor, changing physical backing without copying data or altering either tensor's address.

\smallskip\noindent\textbf{Lending and reclamation.} \emph{Lending:}
The expert cache always retains a floor equal to one layer's experts so that all experts activated by a layer can coexist during execution; all slots above this floor are borrowed and reclaimable. After each batch transition (admission, pause, resume, or completion), the pool lends any remaining free physical blocks to the expert cache, which manages residency with LRU replacement (\S\ref{sec:model}) and populates newly lent slots on demand as experts are loaded. To avoid repeated expert eviction and remapping on the decoding path, \sys keeps one free physical block per running request as headroom for near-term KV-cache growth.

\emph{Reclamation:}
When request state grows, the pool allocates first from available free blocks (including per-request headroom and recently released blocks not yet lent to the cache). Only when free blocks are exhausted does it reclaim borrowed expert slots, taking just enough to satisfy the allocation so warm cached experts are preserved. Reclaiming an expert slot requires no writeback, because host memory holds complete copies of all expert weights.

\smallskip\noindent\textbf{Compatibility and cost.} Fixed virtual address ranges let \sys change physical memory placement while preserving the contiguous tensor layouts expected by GPU kernels. A common approach manages shared pages through a software page table, forcing kernels to chase page indices and requiring custom paged implementations~\cite{kwon2023pagedattention,fang2026rimuru}. \sys instead pushes physical remapping below the kernel interface, so existing expert kernels keep their native address calculations across all quantization formats without needing paged rewrites.

Keeping tensor addresses fixed also preserves CUDA graph replay. The engine captures decoding graphs with fixed tensor pointers and layouts, then replays them across subsequent steps. Because resizing the expert cache or KV cache only maps or unmaps physical blocks within reserved address ranges outside graph replay, dynamic memory reallocation never requires updating or recapturing CUDA graphs.

This virtual-memory indirection incurs minimal overhead: across an 8.69\,s decoding window on the RTX~A6000, host-side mapping management (including synchronization with prior GPU accesses) takes 125\,ms (1.4\%), and block-granularity rounding leaves only 0.04\% of the pool unused.

\subsection{Scheduler}
\label{sec:design-scheduler}

Before each decode step, \sys's scheduler enforces the target concurrency $\hat{\conc}$ by pausing, resuming, or admitting requests and assembling the next batch for the worker. To keep batch changes cheap and protect the steady-state expert cache, it pairs a host-memory state tier with isolated prefill waves.

\smallskip\noindent\textbf{Pausing and the host state tier.}
When the number of running requests exceeds $\hat{\conc}$, the scheduler pauses the most recently admitted requests (e.g., Request~4 in Figure~\ref{fig:design-overview}). This simple rule suffices because Theorem~\ref{thm:follow} (\S\ref{sec:model-follow}) shows that following the per-step peak approximates the offline optimum regardless of admission order, removing any need for global request reordering. To avoid recomputing paused contexts, the worker offloads a paused request's state to a host state tier 
and lends the released GPU blocks to the expert cache; a paused state is discarded and recomputed upon resumption only if host memory is exhausted. On the RTX~A6000, a pause--resume pair costs a fixed \OnlsPauseFixedMs\,ms plus about \OnlsPausePerKMs\,ms per thousand tokens of context, with most resume latency coming from reclaiming blocks from the expert cache instead of copying request state. Across full runs, pauses and resumes account for only \OnlsPauseShareMin--\OnlsPauseShareMax\% of total runtime.

\smallskip\noindent\textbf{Admission and resumption.}
When running concurrency falls below $\hat{\conc}$, the scheduler prioritizes requests that have already begun decoding, then admits waiting requests in arrival order. Before resuming or admitting a candidate, it verifies that the combined request state fits in GPU memory without encroaching on the expert cache's one-layer floor. For any request whose state already resides in the host state tier,
the worker restores it to GPU memory and begins decoding immediately; otherwise, it enters the prefill path.

\smallskip\noindent\textbf{Prefill.}
To minimize prefill's disruption to decoding, \sys isolates long prompts so they avoid stalling running requests and limit perturbation to the steady-state expert cache (\S\ref{sec:model}, \S\ref{sec:design-online-alg}).
Unlike decode steps, which touch only a small subset of experts per layer, long prompts activate nearly every expert regardless of cache capacity.
They therefore face no trade-off between concurrency and cache size: streaming each layer's full expert set once and amortizing the transfer over batched prompt tokens is faster, whereas mixing long prompts into decode steps would flush hot cached experts.
\sys confines long prompts to separate prefill \emph{waves}, loading each layer's experts once to process the batched prompts alongside one piggybacked decode token per running request, so decoding avoids stalls and pure decode steps between waves see minimal cache perturbation.
When GPU execution memory and the host state tier permit, a wave also prefills queued requests ahead of admission and buffers their state in host memory until the scheduler admits them.

Short prompts, such as an agent turn with only a few uncached tokens after a prefix-cache hit, resemble decode steps in expert demand and are processed inline with decoding using on-demand expert loading.
Specifically, prefilling $n$ tokens with $q$ experts selected per token in a layer of $E$ experts makes $nq$ routing selections; under uniform random routing, $E\ln(2E)$ selections leave fewer than one expert unselected ($0.5$ in expectation), marking the point where full-layer wave loading wastes little.
The scheduler therefore takes the on-demand path whenever $nq < E\ln(2E)$ to fetch only missed experts and avoid unnecessary full-layer transfers.

%% file: sections/implementation.tex
\section{Implementation}
\label{sec:impl}

\sys{} builds on FreeToken~\cite{yang2026freetoken} (which draws on mini-SGLang~\cite{mini-sglang}, SGLang, and vLLM). Our three components comprise roughly 12{,}900 lines of code (10{,}100 new or modified, 2{,}700 retained): 730 lines of Python in the concurrency learner, 2{,}900 in the scheduler, and 9{,}200 lines of Python, CUDA, and C++ in the worker. The learner and scheduler run in the engine's process and thread without RPC.

\smallskip\noindent\textbf{Memory safety.}
Because CUDA VMM mappings are not stream-ordered and unmapped accesses fault, safe dynamic remapping alongside CUDA graphs and asynchronous prefetching requires two pool invariants.
\emph{Map before use:} before launching a decode step, the pool acquires and maps all required blocks all-or-nothing and routes padding rows in captured CUDA graphs to permanently mapped sentinel pages and slots.
\emph{Reclaim after use:} released blocks remain mapped until expert-table entries are invalidated and CUDA events confirm that all prior GPU accesses and ordered prefetches have finished.

\smallskip\noindent\textbf{Overhead.}
The concurrency learner takes 20--25\,$\mu$s of CPU time per decode step and 4--15\,ms to refit per round, totaling about 0.04\% of decoding time.

%% file: sections/evaluation.tex
\section{Evaluation}
\label{sec:eval}

We evaluate \sys{} extensively and show that:
\begin{packeditemize}
\item \textbf{Faster end to end} (\S\ref{sec:eval-e2e}). With 64 concurrent sessions, \sys{} delivers up to 1.75$\times$ the decode throughput of the strongest baseline and up to 2.9$\times$ lower P95 completion time, and it finishes a multi-agent build 1.14--6.58$\times$ faster than the baselines.
\item \textbf{Near-optimal scheduling} (\S\ref{sec:eval-policies}). Without knowing request lengths or expert routes, \sys{} averages only 1.4\% more total decode time than an offline schedule that knows all lengths in advance, as Theorem~\ref{thm:follow} predicts.
\item \textbf{Each mechanism contributes} (\S\ref{sec:eval-breakdown}). The unified memory pool, online scheduling, and wave prefill add 1.47$\times$, 1.33$\times$, and 1.15$\times$, for 2.25$\times$ higher decode throughput together.
\end{packeditemize}

\begin{table*}[t]
  \centering
  \footnotesize
  \renewcommand{\arraystretch}{0.92}
  \setlength{\tabcolsep}{3.5pt}
  \begin{tabular*}{\textwidth}{@{}@{\extracolsep{\fill}}lrrllrrrr@{}}
    \toprule
    \multicolumn{3}{c}{GPU} & \multicolumn{1}{c}{CPU (cores)} & \multicolumn{2}{c}{PCIe (GB/s)}
      & \multicolumn{3}{c}{Expert weights in GPU memory} \\
    \cmidrule(lr){1-3} \cmidrule(lr){4-4} \cmidrule(lr){5-6} \cmidrule(l){7-9}
    & VRAM (GB) & BW (GB/s) & & Link & H2D & UD-IQ2\_XS & UD-IQ3\_XXS & UD-IQ4\_XS \\
    \midrule
    RTX 4090 & 24 & 1,008 & i9-14900KF (8P+16E) & Gen4, 31.5 & 18.4 & 34.2\% & 29.8\% & 24.6\% \\
    RTX 5090 & 32 & 1,792 & 2$\times$ EPYC 9135 (2$\times$16) & Gen5, 63.0 & 57.1 & 56.1\% & 47.9\% & 39.1\% \\
    RTX A6000 & 48 & 768 & 2$\times$ EPYC 7313 (2$\times$16) & Gen4, 31.5 & 26.7 & 95.5\% & 81.0\% & 66.7\% \\
    \bottomrule
  \end{tabular*}
  \caption{\textbf{Testbed.} Nominal GPU VRAM/bandwidth, PCIe link/measured H2D bandwidth, and initial GPU expert-weight share.}
  \label{tab:eval-hardware}
\end{table*}

\subsection{Experimental Setup}
\label{sec:eval-setup}

\smallskip\noindent\textbf{Models and hardware.}
We use Qwen3.8-Flash-Next (125B parameters) at three GGUF quantizations on an RTX~4090, an RTX~5090, and an RTX~A6000 (Table~\ref{tab:eval-hardware}).
These nine settings span the offloading regimes: with no requests running, GPU memory holds 24.6\% (RTX~4090, UD-IQ4\_XS) to 95.5\% (RTX~A6000, UD-IQ2\_XS) of the expert weights.
For generality, we also evaluate GLM-5.3-Flash (UD-IQ2\_XXS) and Qwen3.6-35B-A3B (FP8).

\smallskip\noindent\textbf{Workloads.}
(1) \emph{Coding-agent trajectories} from SWE-rebench~\cite{badertdinov2025swerebench}, with growing context across sequential calls; (2) \emph{AIME long reasoning}, comprising AIME~2025 solutions averaging 16.3K output tokens with a 70.8K maximum; (3) \emph{WorldBuild Bench}~\cite{worldbuild-bench}, with eight parallel agents; and (4) \emph{ShareGPT}~\cite{sharegpt} for short chat. We keep requests queued under sustained load, which tests batching control rather than single-request speed.

\smallskip\noindent\textbf{Baselines.}
We compare \sys{} end-to-end against four local engines: \textbf{Strata}~0.2.11~\cite{strata-batching}, a highly optimized open-source local MoE engine with over 450 contributors and the best-performing baseline; \textbf{FreeToken}~0.2.2~\cite{yang2026freetoken,freetoken-code}; \textbf{llama.cpp} build b12590~\cite{llamacpp-moecache}; and \textbf{Ollama}~0.40~\cite{ollama}. All engines run the same checkpoints without speculative decoding; unless noted, \sys{} uses combined CPU--PCIe execution (\S\ref{sec:model-step}).

To isolate scheduling effects (\S\ref{sec:eval-policies}), we implement three existing policies inside \sys{}. \emph{One at a time} serves requests serially, the default in Strata, llama.cpp, and Ollama. \emph{Max-context reservation} fixes concurrency and preallocates the maximum context per slot, as all four engines do. \emph{Memory-greedy} follows \textbf{vLLM}'s continuous batching~\cite{kwon2023pagedattention}, admitting requests until the expert cache reaches its minimum floor. We also evaluate two offline LP schedules (Appendix~\ref{app:lp}) computed with known request lengths and executed on real hardware: \emph{Best (routing unknown)} uses the fitted miss model, while \emph{Best (routing known)} also uses recorded expert routes.

\begin{figure*}[t]
  \centering
  \includegraphics[width=1.0\textwidth]{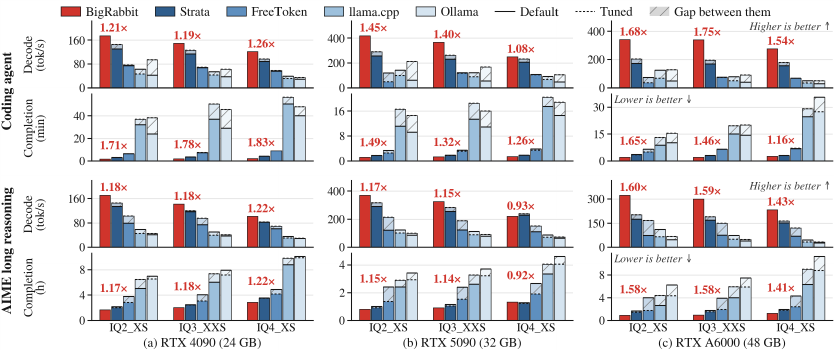}
  \caption{\textbf{End-to-end engine comparison:} Coding-agent (top) and AIME (bottom) decode throughput ($\uparrow$) and completion time ($\downarrow$). Bars overlay default (solid) and tuned (dashed) runs (hatched); labels show \sys{} speedup over best baseline.}
  \label{fig:eval-throughput}
\end{figure*}

\subsection{End-to-End Comparison}
\label{sec:eval-e2e}

\smallskip\noindent\textbf{Concurrent sessions on a shared machine.}
\label{sec:eval-throughput} We verify that the full \sys{} engine serves many concurrent sessions on one machine faster than existing local engines without sacrificing request latency. We run 64 closed-loop sessions with a 131,072-token limit on the coding-agent and AIME workloads, measuring steady-state decode throughput alongside mean and P95 request completion time, which includes admission delay. For AIME, we sample a mid-run window to capture long-context decoding. We evaluate each baseline twice, with its default concurrency and a tuned value: the power of two that yields the highest decode throughput in 3\,min trials, each with 1\,min of warm-up and 2\,min of measurement.

\sys{} achieves higher decode throughput than every baseline in all but one setting, and on coding agents it also lowers mean (Figure~\ref{fig:eval-throughput}) and P95 completion time. 
Strata fixes concurrency and reserves a full context per slot, whereas \sys{} sizes the batch to the memory footprint of active requests and lends the remaining capacity to the expert cache. On coding agents (Figure~\ref{fig:eval-throughput}, top), \sys{} improves decode throughput over Strata, the strongest baseline, by 1.39$\times$ on average and up to 1.75$\times$, while reducing mean completion time by 1.16--1.83$\times$. Its P95 completion time is 1.2--2.9$\times$ lower than that of FreeToken, the best baseline at P95, and 1.4--3.1$\times$ lower than Strata's, so \sys{} keeps its lead at the tail despite pausing requests. Speedups are largest on RTX~A6000, the GPU with the most memory, where \sys{} sustains more than 20 concurrent requests, compared with about 8 on RTX~4090 and 10--13 on RTX~5090. On AIME (bottom), long contexts lower optimal concurrency and reduce the speedup to 1.27$\times$ on average and up to 1.60$\times$ over the best baseline. The one loss is AIME on RTX~5090 at UD-IQ4\_XS, where initial residency is 39.1\% and batching headroom is limited: the gain from batching does not outweigh Strata's faster base execution, and \sys{} reaches 0.93$\times$ Strata's decode throughput.

Manually tuning baseline concurrency does not close this gap and is unreliable (Figure~\ref{fig:eval-throughput}). Tuning improves Strata's coding-agent throughput by 10\%--18\%, yet degrades llama.cpp in every setup because the concurrency chosen in short trials is no longer optimal over a full run. Tuning decode throughput alone can also hurt latency. On RTX~5090 at UD-IQ2\_XS, running Ollama with four slots raises decode throughput from 60.1 to 212.1\,tokens/s, but cuts prefill throughput from 1,078 to 568\,tokens/s and increases mean coding-request completion time from 554 to 873\,s.

\smallskip\noindent\textbf{Multi-agent task completion.}
\label{sec:eval-agents} We replay a WorldBuild Bench 3D-scene build on RTX~5090 (UD-IQ2\_XS): eight parallel agents issue 953 requests over 48 steps, with 24K-token median prompts and 60-token median outputs. Baselines are serial Strata, four-slot tuned Strata and FreeToken, and six-slot tuned llama.cpp and Ollama.

\sys{} finishes the build first, in 15.9\,min (Figure~\ref{fig:eval-agents}), against 18.0\,min for tuned Strata (1.14$\times$), 22.8\,min for serial Strata (1.44$\times$), and 46--104\,min for FreeToken, llama.cpp, and Ollama (2.88--6.58$\times$). Strata loses its time outside decoding: its four-slot mode decodes each request faster (3.9 vs.\ 6.7\,s) but spends 4.6\,s in queueing and prefill (vs.\ 0.7\,s), while its serial mode leaves up to seven agents idle.

\begin{figure*}[t]
  \centering
  \includegraphics[width=1.0\textwidth]{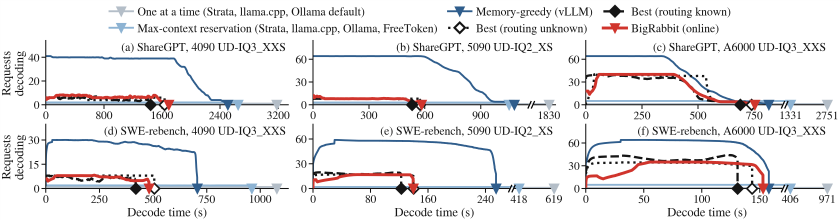}
  \caption{\textbf{Batching policy comparison:} Requests decoding over time under each policy; time-axis markers indicate completion.}
  \label{fig:eval-fixed}
\end{figure*}

\subsection{Scheduling Quality}
\label{sec:eval-policies}

We now isolate the scheduler from the rest of the engine, first on steady workloads and then on a shifting one.

\smallskip\noindent\textbf{Steady workloads: online versus offline optimal.}
\label{sec:eval-steady}
We empirically test Theorem~\ref{thm:follow}, which shows that following the peak at every step keeps total decode time close to that of an offline schedule that knows every request length. Holding all else fixed, we vary \sys{}'s batching policy across three GPUs; RTX~4090 and RTX~A6000 use UD-IQ3\_XXS quantization, and RTX~5090 uses UD-IQ2\_XS. Each GPU runs two workloads: 128 simultaneous ShareGPT requests and 512 coding-agent requests in 64 trajectories of eight sequential calls. In these six settings, \sys{} closely tracks the offline schedules without knowing request lengths or expert routes; Figure~\ref{fig:eval-fixed} plots requests decoding over time under each policy. \sys{} averages 1.4\% higher total decode time than Best (routing unknown) and keeps decode throughput within 14.8\% of Best (routing known). The remaining gap arises from initialization and from newly admitted prefills briefly perturbing the expert cache beyond the steady-state model.

While staying close to the offline schedules, \sys{} outperforms all three existing policies in every setting because each underuses the GPU or thrashes the expert cache. One at a time decodes one request per step, underusing the GPU; \sys{} outperforms it by 1.88--6.35$\times$ in decode throughput. Max-context reservation strands KV memory in preallocated slots, starving the expert cache and capping concurrency at 2--5; \sys{} outperforms it by 1.56--3.00$\times$. Memory-greedy errs the other way. On RTX~4090 and RTX~5090, it admits 30--64 requests versus \sys{}'s 5--17, thrashing the expert cache; \sys{} achieves 1.47--1.86$\times$ higher throughput. On RTX~A6000, where initial residency is 81.0\% and thrashing is limited, \sys{} remains 3\%--8\% faster.

\label{sec:eval-context}

\smallskip\noindent\textbf{Online adaptation.}
To show \sys{} follows the peak as request memory shifts, we alternate short ShareGPT ($<$2.2K tokens) with long AIME and coding-agent requests ($\sim$50K tokens) on RTX~A6000 (UD-IQ3\_XXS). We compare against a fixed batch size of 40 (initially optimal) and \emph{traditional load control}, which combines TCP slow start~\cite{jacobson1988congestion} and database adaptive load control~\cite{heiss1991adaptive}: every $S=128$-step round, it doubles the batch size until throughput drops, reverts to the best, and steps by one, reversing on drops. It still relies on our analysis: Theorem~\ref{thm:peak} guarantees a unique optimum and Theorem~\ref{thm:follow} ensures peak tracking suffices.

\begin{figure}[t]
  \centering
  \includegraphics[width=0.95\textwidth]{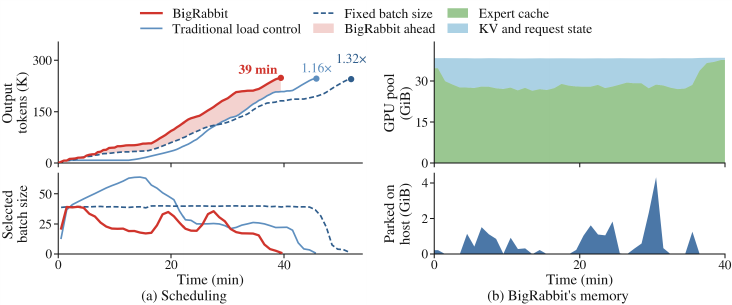}
  \caption{\textbf{Component analysis on mixed workload:} (a)~\sys{} vs.\ fixed-40 and load control; (b)~GPU experts/state (top), paused host state (bottom).}
  \label{fig:eval-context}
\end{figure}

Because \sys{} predicts the peak from request memory, it finishes first (Figure~\ref{fig:eval-context}a), taking 39\,min compared with 46\,min for load control (1.16$\times$) and 52\,min for fixed-40 (1.32$\times$). It drops below 20 requests during long phases and climbs above 33 within 2\,min when short requests return. Fixed-40 cannot adapt: in long phases its batch is too large, so request state shrinks the expert cache, causing 2.7$\times$ more misses and lower decode throughput than \sys{}. Load control must re-search after each shift: early doubling admits the arriving long requests together, so it stalls above 40 requests for 8.4\,min and decode throughput drops.

\smallskip\noindent\textbf{Unified memory pool.}
The pool keeps GPU memory utilized as request state and the expert cache rebalance (Figure~\ref{fig:eval-context}b). In this run, at most 0.10\,GiB of the 38.5\,GiB budget goes unallocated. As load alternates between about 35 short and 19 long requests, request state spans 8.9--11.8\,GiB while the cache adjusts to fill the remaining budget, reaching 37.7\,GiB during drain; host memory buffers up to 4.3\,GiB of paused state. Statically reserving the 11.8\,GiB maximum would cap the cache at 26.7\,GiB, 1.2\,GiB below the pool's mean and 11\,GiB below drain.

\subsection{Ablation Study}
\label{sec:eval-ablation}
\label{sec:eval-breakdown}

\begin{figure}[t]
  \centering
  \includegraphics[width=0.86\textwidth]{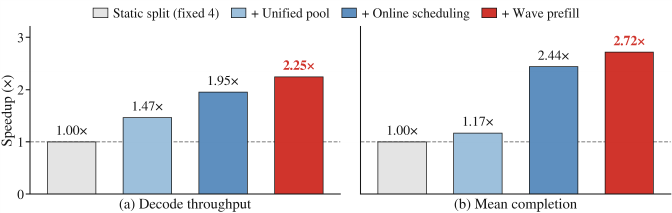}
  \caption{\textbf{Ablation study:} (a)~Decode throughput and (b)~mean completion speedup over the static split.}
  \label{fig:eval-ablation}
\end{figure}

Each mechanism contributes to the gains (Figure~\ref{fig:eval-ablation}). On coding agents (RTX~5090, UD-IQ2\_XS), we start from a static partition reserving the model's native 262K-token context per slot at concurrency four and add one mechanism at a time. The unified memory pool reclaims unused KV space and raises decode throughput by 1.47$\times$ at the same concurrency. Online scheduling tracks the peak (\S\ref{sec:eval-policies}) and adds a further 1.33$\times$; wave prefill piggybacks decode onto prefill batches for another 1.15$\times$. Together, they yield 2.25$\times$ higher decode throughput.

\subsection{Generality Across Models}
\label{sec:eval-models}
We evaluate Qwen3.6-35B-A3B on RTX~5090 and GLM-5.3-Flash on RTX~A6000. The batch sweeps of Qwen3.6-35B-A3B in Figure~\ref{fig:bg-throughput}(c) and GLM-5.3-Flash (PCIe-only) in Figure~\ref{fig:bg-throughput}(d) match the performance model's two predictions. Each shows a single throughput peak that shifts to smaller batch sizes as context grows from 1K to 30K: from 16 to 4 on Qwen3.6-35B-A3B and from 4 to 2 on GLM-5.3-Flash. GLM-5.3-Flash's peak shifts less because top-$k$ sparse attention bounds compute and multi-head latent attention (MLA) compresses KV state, limiting request memory growth to 2.1$\times$ versus 5.2$\times$ on Qwen3.6-35B-A3B. Its time-per-token trough is also flat (\S\ref{sec:online-theory}), leaving the best batch size only 11\% faster than One at a time. We then evaluate both models online on a mixed coding-agent and AIME workload.

\begin{figure}[t]
  \centering
  \includegraphics[width=0.95\textwidth]{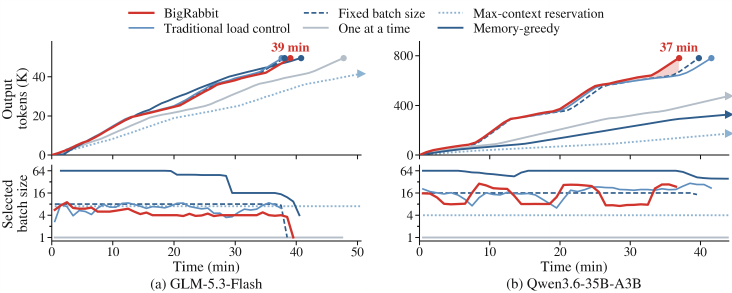}
  \caption{\textbf{Batching policy comparison on other models.}}
  \label{fig:eval-models-online}
\end{figure}

Online gains depend on how far the peak shifts (Figure~\ref{fig:eval-models-online}).
On Qwen3.6-35B-A3B, where the peak shifts from 16 to 4, \sys{} reaches 582\,tokens/s in decode throughput. This is 1.10--1.17$\times$ that of fixed-16 and load control, and 2.65--6.79$\times$ that of the three existing policies: One at a time, Memory-greedy, and Max-context reservation.
On GLM-5.3-Flash, combined CPU--PCIe execution places the flat trough near 8 with minimal shift.
Consistent with our flat-trough analysis, both unimodality-based controllers match fixed-8 within 4\%, reaching 41.0\,tokens/s for \sys{} and 42.6\,tokens/s for load control compared with 42.5\,tokens/s for fixed-8.
Without manual tuning, \sys{} still outperforms One at a time, Memory-greedy, and Max-context reservation by 1.22--1.83$\times$ in decode throughput.

%% file: sections/discussion.tex
\section{Discussion}
\label{sec:discussion}

\smallskip\noindent\textbf{Modeling objective and routing approximation.}
First, our formulation targets only aggregate decode throughput via $g(\conc;\mmass)$ rather than latency objectives such as TPOT SLOs.
Yet Theorem~\ref{thm:follow} holds for any admission order, so a fairness or deadline policy can choose which requests to pause at little throughput cost, and the same model can bound TPOT by minimizing $g$ under a step-time limit.
Second, predicting future token-to-expert routes online is difficult, so we approximate inter-request expert overlap statistically through $\wset(\conc,T)$.
The batch choice is robust to this error because $g$ is flat near its minimum (\S\ref{sec:design-learner}). Since this approximation omits per-request routing, the scheduler cannot group batches by shared experts, leaving the gap between \emph{Best (routing unknown)} and \emph{Best (routing known)} in \S\ref{sec:eval-policies}; closing it requires lightweight online estimates of expert affinity.

\smallskip\noindent\textbf{Serving and deployment scope.}
Three practical boundaries remain as future work.
First, \sys targets autoregressive decoding; speculative decoding~\cite{leviathan2023speculative} verifies multiple draft tokens per step, altering the step's expert working set and requiring an extended model of drafting, verification, and acceptance rates.
Second, active requests keep their KV caches on GPU; combining sparse attention~\cite{tang2024quest} with KV offloading~\cite{lee2024infinigen} would require accounting for KV misses alongside expert misses in the shared pool.
Third, our learner aggregates historical summaries without decay and targets a single GPU; handling abrupt workload-distribution shifts calls for exponential decay, while multi-GPU deployments need cross-GPU coordination.

%% file: sections/related_work.tex
\section{Related Work}
\label{sec:related}

\smallskip\noindent\textbf{MoE offloading and shared GPU memory.}
Prior MoE offloading systems optimize placement or memory partitioning rather than online concurrency.
Offline cost models search batch sizes and tensor placement for batch jobs~\cite{sheng2023flexgen,cao2025moe,fang2025klotski,yuan2026moe,wang2025accelerating}, while online engines partition GPU memory for a fixed concurrency or split misses between CPU and PCIe~\cite{zhang2026wisp,yang2026freetoken}.
To share GPU memory dynamically, prior engines use page-table-aware kernels~\cite{fang2026rimuru} or CUDA virtual memory under fixed addresses, as pioneered for KV caches~\cite{prabhu2025vattention} and extended to experts under allocation or batch pressure~\cite{kim2026vamp,liu2026fluxmoe}.
\sys reuses such remapping as an enabling mechanism; its contribution is a performance model that determines how many requests to run.

\smallskip\noindent\textbf{Concurrency control and scheduling theory.}
Prior LLM concurrency controllers regulate active sessions around KV-cache pressure using AIMD or predicted context budgets~\cite{chen2026concur,lu2026cache}.
Similarly, theoretical scheduling models derive latency bounds, admission thresholds, or batching policies under a KV-cache budget~\cite{pang2025dynamic,jaillet2025online,feng2026competitive,ao2025optimizing}, but assume GPU-resident weights and omit weight-transfer costs.
Under expert offloading, adding requests shrinks the expert cache and creates an interior throughput peak; \sys incorporates this expert-miss cost into step time and proves that tracking the per-step peak stays within $1+\epsmix+\delta$ of an offline schedule.

%% file: sections/conclusion.tex
\section{Conclusion}
\label{sec:conclusion}

Under expert offloading, continuous batching until GPU memory fills no longer maximizes throughput because request state displaces cached experts.
We prove that per-token decode time has a unique, shifting concurrency peak, and that following it approximates an offline clairvoyant schedule.
Guided by this model, \sys fits two workload parameters online and adjusts batches at low overhead via a CUDA-VMM unified memory pool, host-backed pausing, and wave prefill.
\sys averages within 1.4\% of an offline LP schedule and reaches up to 1.75$\times$ Strata's decode throughput.

%% file: sections/appendix_arxiv.tex
\section{Miss Model Derivation and Hybrid Penalty}
\label{app:model}

For brevity throughout the appendix, we write $\tau(\conc,C)$ for the decode step time $T_{\mathrm{step}}(\conc,C)$ in Eq.~\eqref{eq:step-realized}.
Let $J$ be the number of MoE layers, $E$ the experts per layer, and $q$ the experts activated per token per layer, so $W=JE$ is the total number of experts and $r=Jq$ is the number of experts a token activates in one step.

\subsection{Working-Set and LRU Miss Law}
\label{app:miss-law}

We formalize the four steps of \S\ref{sec:model-laws} that yield Model~\ref{model:miss}:

\begin{enumerate}\setlength{\itemsep}{2pt}\setlength{\topsep}{2pt}
\item \emph{Expert popularity.} Each expert $i\in\{1,\dots,W\}$ has an activation rate $\lambda_i$ per token. Under the independent reference model, $n$ independent tokens leave expert $i$ untouched with probability $e^{-n\lambda_i}$ (approximating $(1-p_i)^n$ for small $p_i\approx q/E$). By linearity of expectation (which holds even though the $q$ experts selected by one token within a layer are mutually distinct), $n$ tokens touch $W\bigl(1-\mathbb{E}[e^{-n\lambda}]\bigr)$ distinct experts in expectation, where $\lambda$ is drawn uniformly from $\{\lambda_i\}$.
\item \emph{Skewed popularity ($\alpha$).} Modeling $\lambda$ with a Gamma distribution of shape $\alpha>0$ and scale $\theta>0$ gives the Laplace transform $\mathbb{E}[e^{-n\lambda}]=(1+\theta n)^{-\alpha}$~\cite{fisher1943relation,efron1976estimating}, hence
\[
\Phi(n) = W\bigl[1-(1+\theta n)^{-\alpha}\bigr].
\]
Matching a single token's expected activation count $\Phi(1)=r=Jq$ yields $(1+\theta)^{-\alpha}=1-r/W=1-q/E$, fixing $\theta=(1-q/E)^{-1/\alpha}-1>0$. Writing the mean popularity as $\rho=\alpha\theta$ (with $\rho\approx q/E$ for small $q/E$) recovers the parameterization $\Phi(n)=W[1-(1+\rho n/\alpha)^{-\alpha}]$ used in \S\ref{sec:model-laws}. As $\alpha\to\infty$, $(1+\theta n)^{-\alpha}\to(1-q/E)^n$, recovering uniform routing.
\item \emph{Within-request reuse ($\beta$).} Following the working-set model~\cite{denning1972properties}, $\conc$ requests decoding for $T$ consecutive steps act as $n=\conc T^{\beta}$ effective independent tokens with $\beta\in(0,1]$, yielding the working-set curve
\begin{equation}
\label{eq:app-law}
\wset(\conc,T)=\Phi(\conc T^{\beta})=W\bigl[1-(1+\theta\,\conc\,T^{\beta})^{-\alpha}\bigr],
\end{equation}
with $D(\conc)=\wset(\conc,1)=\Phi(\conc)$. Clearly $\wset(\conc,0)=0$, $\wset\to W$ as $T\to\infty$, and $\partial_T\wset=W\alpha\theta\beta\,\conc\,T^{\beta-1}(1+\theta\conc T^{\beta})^{-\alpha-1}>0$ is non-increasing in $T$ for $0<\beta\le 1$, so $\wset$ is increasing and concave in $T$.
\item \emph{LRU window identity.} Under Che's approximation~\cite{che2002hierarchical,fricker2012versatile} in steady state, an LRU cache of $C$ slots holds the experts touched in the most recent $T_C$ steps, where $\wset(\conc,T_C)=C$. A decode step misses those experts it activates outside that window:
\begin{equation}
\label{eq:app-lru-law}
X(\conc,C)=
\begin{cases}
U_1-C(2U_1-U_2)/U_1, & 0\le C<U_1,\\[2pt]
\wset(\conc,T_C+1)-C, & U_1\le C<W,\\[2pt]
0, & C\ge W,
\end{cases}
\end{equation}
where $U_1=\wset(\conc,1)=D(\conc)$ and $U_2=\wset(\conc,2)$. The linear segment for $C<U_1$ extends the miss law continuously when the cache holds less than one step's working set.
\end{enumerate}

\begin{lemma}[Monotonicity and convexity of $X$]
\label{lem:app-misslaw}
For any $\alpha>0$, $0<\beta\le 1$, and $\conc>0$, the map $C\mapsto X(\conc,C)$ in Eq.~\eqref{eq:app-lru-law} is continuous, non-increasing, and convex on $[0,\infty)$. Consequently, for any $\pi(\conc)\ge 0$, $\tau(\conc,C)$ is non-increasing and convex in $C$, and $g(\conc;\mmass)$ is non-decreasing and convex in $\mmass$.
\end{lemma}
\begin{proof}
Write $u(T)=\wset(\conc,T)=\Phi(\conc T^{\beta})$, which is increasing and concave on $[0,\infty)$ with $u(0)=0$.

\emph{Middle segment ($U_1\le C<W$).} Here $X=u(T_C+1)-u(T_C)$ with $T_C=u^{-1}(C)\ge 1$ increasing in $C$. Because $u$ is concave, $u(T+1)-u(T)$ is non-increasing in $T$, so $X$ is non-increasing in $C$, with derivative
\[
\frac{dX}{dC}=\frac{u'(T_C+1)-u'(T_C)}{u'(T_C)}=\frac{u'(T_C+1)}{u'(T_C)}-1.
\]
Setting $y=\theta\conc$, $\log u'(T)=\mathrm{const}+(\beta-1)\log T-(\alpha+1)\log(1+yT^{\beta})$. Differentiating twice gives $(1-\beta)/T^2\ge 0$ for the first term, and
\[
\frac{d^2}{dT^2}\log(1+yT^{\beta})=\frac{y\beta\,T^{\beta-2}\bigl[(\beta-1)-yT^{\beta}\bigr]}{(1+yT^{\beta})^2}<0,
\]
which becomes positive after multiplying by $-(\alpha+1)$. Hence $\log u'$ is convex, $u'(T+1)/u'(T)$ is non-decreasing in $T$, and $dX/dC$ is non-decreasing in $C$; thus $X$ is convex on $[U_1,W)$.

\emph{Low segment ($0\le C<U_1$) and junction ($C=U_1$).} The low segment has slope $-(2U_1-U_2)/U_1\le 0$ since $U_2=\Phi(\conc 2^{\beta})\le\Phi(2\conc)\le 2\Phi(\conc)=2U_1$. Both segments evaluate to $U_2-U_1$ at $C=U_1$, giving continuity. The left slope is $(U_2-U_1)/U_1-1$ and the right slope is $r_0-1$ with $r_0=u'(2)/u'(1)$. By convexity of $\log u'$, $u'(T+1)\le r_0\,u'(T)$ for $T\in(0,1]$; integrating over $(0,1]$ gives $U_2-U_1\le r_0 U_1$, so the left slope does not exceed the right slope, preserving convexity across $C=U_1$.

\emph{Upper end and consequences.} As $C\to W^-$, $T_C\to\infty$, $X\to 0^+$, and $dX/dC\to 0^-$, joining $X=0$ for $C\ge W$ smoothly. Since $\tau(\conc,C)$ is affine in $X(\conc,C)$ with slope $\pi(\conc)\ge 0$, $\tau(\conc,\cdot)$ is non-increasing and convex; $g(\conc;\mmass)=\tau(\conc,\Mem-\conc\mmass)/\conc$ composes it with a decreasing affine map.
\end{proof}

\subsection{Step-Time Model and Hybrid Miss Penalty}
\label{app:step-law}

Let $\tFix$ denote the fixed per-step GPU overhead without misses, and let $\cPcie$ and $\cCpu$ ($\cCpu\le\cPcie$) denote the per-layer fixed launch overheads when using the PCIe transfer lane and the CPU compute lane, respectively.

\begin{lemma}[Step time under pure PCIe and hybrid execution]
\label{lem:app-step}
Assume layers execute sequentially and each layer's miss-handling time adds to its GPU time. Under pure PCIe execution (all misses fetched at $\tPcie$ per expert) or combined CPU--PCIe execution (misses split across PCIe at $\tPcie$ and CPU at $\tCpu$ per expert), whenever every layer incurs sufficient misses to use its active lanes,
\begin{equation}
\label{eq:app-step-full}
\tau(\conc,C)=t_0+c\,\conc+d\,D(\conc)+\pi\,X(\conc,C),
\end{equation}
where:
\begin{itemize}\setlength{\itemsep}{1pt}\setlength{\topsep}{2pt}
\item \emph{Pure PCIe:} $\pi=\tPcie$ and $t_0=\tFix+J\,\cPcie$;
\item \emph{Combined CPU--PCIe:} $\pi=\dfrac{\tPcie\tCpu}{\tPcie+\tCpu}$ (Eq.~\eqref{eq:price}) and $t_0=\tFix+J\,\dfrac{\cPcie\tCpu+\cCpu\tPcie}{\tPcie+\tCpu}$.
\end{itemize}
\end{lemma}
\begin{proof}
Fix a layer with $m$ misses. Under pure PCIe, all $m$ misses are fetched at cost $\cPcie+m\tPcie$ for $m\ge 1$ (and $0$ for $m=0$), giving $\pi=\tPcie$ and $t_0=\tFix+J\cPcie$ upon summing over the $J$ layers.

Under combined CPU--PCIe execution with a real split $F\in[0,m]$ fetched over PCIe and $m-F$ computed on the CPU, running both lanes takes $h(F)=\max(\cPcie+F\tPcie,\;\cCpu+(m-F)\tCpu)$. This is minimized where the two lines cross at $F^\star=(\cCpu-\cPcie+m\tCpu)/(\tPcie+\tCpu)=\tCpu(m-m_0)/(\tPcie+\tCpu)$, where $m_0=(\cPcie-\cCpu)/\tCpu\ge 0$, yielding
\[
h(F^\star)=b+\pi m,\qquad b=\frac{\cPcie\tCpu+\cCpu\tPcie}{\tPcie+\tCpu},\quad \pi=\frac{\tPcie\tCpu}{\tPcie+\tCpu}.
\]
Because $\cCpu\le\cPcie$, we have $F^\star\le m$ always and $F^\star\ge 0$ whenever $m\ge m_0$. Comparing against single-lane execution shows that $h(F^\star)$ is optimal whenever $m\ge\max(1,m_0)$; for $0\le m<\max(1,m_0)$, CPU-only execution (or zero cost at $m=0$) costs strictly less than $b+\pi m$. Summing over all $J$ layers and taking expectations with $\mathbb{E}[\sum_{\ell=1}^J m_\ell]=X(\conc,C)$ yields Eq.~\eqref{eq:app-step-full} (and an upper bound when some layers have fewer than $\max(1,m_0)$ misses). Rounding $F^\star$ to an integer split increases a layer's miss time by at most $\min(u\tCpu,(1-u)\tPcie)\le\pi$ (where $u=F^\star-\lfloor F^\star\rfloor$), adding at most $J\pi$ across all layers.
\end{proof}

\section{Proof of Theorem~\ref{thm:peak}}
\label{app:peak}

Throughout this section, let $\alpha>0$, $0<\beta<1$, $0<\Mem<W$, $\mmass>0$, $t_0>0$, and $c,d\ge 0$.
Define $\gamma=\frac{1}{\beta}-1>0$, $n_C=\Phi^{-1}(C)$, $T_C(\conc)=(n_C/\conc)^{1/\beta}$, and $Q(\conc)=D(\conc)-\conc D'(\conc)$.
Because $D(\conc)=\Phi(\conc)$ satisfies $\Phi'(n)=W\alpha\theta(1+\theta n)^{-\alpha-1}>0$, $\Phi''<0$, and $\Phi'''>0$ with $\Phi(0)=0$, we have $0<Q(\conc)<D(\conc)<W$ and $Q'(\conc)=-\conc D''(\conc)>0$ for all $\conc>0$.

\smallskip\noindent\textbf{Continuum form and conditions.}
Replacing the one-step difference $\wset(\conc,T_C+1)-\wset(\conc,T_C)$ in Model~\ref{model:miss} by the derivative $\partial_T\wset(\conc,T)\big|_{T=T_C}$ gives the continuum miss law:
\[
X_c(\conc,C)=\beta\,\conc^{1/\beta}\,\Psi(C),\qquad \Psi(C)=\Phi'(n_C)\,n_C^{-\gamma},
\]
since $\partial_T\wset(\conc,T)=\beta\conc T^{\beta-1}\Phi'(\conc T^\beta)$ and $\conc T_C^{\beta}=n_C$.
Along the memory line $C=\Mem-\conc\mmass$, the per-token cost under $X_c$ is
\[
g_c(\conc;\mmass)=c+\frac{t_0+d\,D(\conc)}{\conc}+\pi(\conc)\,\mu_c(\conc;\mmass),
\]
where $\mu_c(\conc;\mmass)=X_c(\conc,\Mem-\conc\mmass)/\conc=\beta\,\conc^{\gamma}\Psi(\Mem-\conc\mmass)$.

We prove Theorem~\ref{thm:peak} for any continuously differentiable miss penalty $\pi(\conc)>0$ that is non-decreasing with $\conc\pi'(\conc)$ non-decreasing on $(0,\Mem/\mmass)$ (condition~$(\Pi)$, which includes all constant penalties of Lemma~\ref{lem:app-step} as well as affine and convex non-decreasing penalties).
The threshold in Theorem~\ref{thm:peak} is $D_{\min}=W\,S(\alpha,\beta)$, where $S(\alpha,\beta)=0$ for $\beta\le\frac{1}{2}$ and, for $\beta>\frac{1}{2}$,
\begin{equation}
\label{eq:app-S}
S(\alpha,\beta)=\beta\,\alpha(\alpha+1)\frac{y_*^{2}}{(1+y_*)^{\alpha+2}}-\Bigl[1-(1+y_*)^{-\alpha}-\frac{\alpha\,y_*}{(1+y_*)^{\alpha+1}}\Bigr],\qquad y_*=\frac{2\beta-1}{1+\alpha\beta}.
\end{equation}

\begin{lemma}[Shape of $\Psi$]
\label{lem:app-psi}
On $(0,W)$, $\Psi$ is positive, strictly decreasing, and strictly convex, with $\lim_{C\to 0^+}\Psi(C)=\infty$. Moreover,
\begin{gather*}
-\Psi'(C)=n^{-\gamma}\Bigl[\frac{(\alpha+1)\theta}{1+\theta n}+\frac{\gamma}{n}\Bigr]_{n=n_C},\\
\lambda(C):=-\frac{\Psi'(C)}{\Psi(C)}=\frac{1}{\Phi'(n_C)}\Bigl[\frac{(\alpha+1)\theta}{1+\theta n_C}+\frac{\gamma}{n_C}\Bigr].
\end{gather*}
\end{lemma}
\begin{proof}
Since $dn_C/dC=1/\Phi'(n_C)$ and $\Phi''(n)/\Phi'(n)=-(\alpha+1)\theta/(1+\theta n)$, applying the chain rule to $\Psi(C)=\Phi'(n_C)n_C^{-\gamma}$ gives
\[
\Psi'(C)=n_C^{-\gamma}\Bigl[\frac{\Phi''(n_C)}{\Phi'(n_C)}-\frac{\gamma}{n_C}\Bigr]=-n_C^{-\gamma}\Bigl[\frac{(\alpha+1)\theta}{1+\theta n_C}+\frac{\gamma}{n_C}\Bigr].
\]
Every factor in $-\Psi'(C)$ is positive and strictly decreasing in $n_C$, and $n_C=\Phi^{-1}(C)$ is strictly increasing in $C$; hence $-\Psi'(C)$ is positive and strictly decreasing in $C$, so $\Psi$ is strictly decreasing and strictly convex. As $C\to 0^+$, $n_C\to 0^+$, $\Phi'(n_C)\to W\alpha\theta>0$, and $n_C^{-\gamma}\to\infty$, so $\Psi(C)\to\infty$.
\end{proof}

\begin{lemma}[Closed form of $D_{\min}$]
\label{lem:app-S}
Let $N(\conc)=-\conc^{2}D''(\conc)$. Then $\sup_{\conc>0}\bigl[\beta N(\conc)-Q(\conc)\bigr]=W\,S(\alpha,\beta)=D_{\min}$.
\end{lemma}
\begin{proof}
Setting $y=\theta\conc$, we have $[\beta N(\conc)-Q(\conc)]/W=f(y)$, where
\[
f(y)=\beta\alpha(\alpha+1)y^{2}(1+y)^{-\alpha-2}-\bigl[1-(1+y)^{-\alpha}-\alpha y(1+y)^{-\alpha-1}\bigr].
\]
Differentiating gives
\[
f'(y)=\alpha(\alpha+1)\,y\,(1+y)^{-\alpha-3}\bigl[(2\beta-1)-(1+\alpha\beta)\,y\bigr]
\]
with $f(0)=0$. If $\beta\le\frac{1}{2}$, then $f'(y)\le 0$ for all $y>0$, so $\sup_{y>0}f(y)=0$. If $\beta>\frac{1}{2}$, $f$ strictly increases on $(0,y_*)$ and strictly decreases on $(y_*,\infty)$, attaining its supremum $S(\alpha,\beta)$ at $y_*=(2\beta-1)/(1+\alpha\beta)$.
\end{proof}

\begin{lemma}[Scaled balance and single crossing]
\label{lem:app-cross}
Along $C=\Mem-\conc\mmass$, define the marginal sharing saving $L(\conc)=t_0+d\,Q(\conc)$ and the marginal miss penalty $R(\conc)=\conc^{2}\frac{d}{d\conc}\bigl[\pi(\conc)\mu_c(\conc;\mmass)\bigr]$. Under condition~$(\Pi)$ and $t_0\ge d\,D_{\min}$:
\begin{enumerate}\setlength{\itemsep}{1pt}\setlength{\topsep}{2pt}
\item[(i)] $\conc^{2}g_c'(\conc;\mmass)=R(\conc)-L(\conc)$;
\item[(ii)] $R(\conc)/\conc^{1/\beta}$ strictly increases from $\beta\gamma\pi(0^+)\Psi(\Mem)$ to $\infty$ as $\conc$ runs from $0$ to $\Mem/\mmass$, with $R(\conc)\to 0$ as $\conc\to 0^+$;
\item[(iii)] $L(\conc)/\conc^{1/\beta}$ is positive and non-increasing on $(0,\infty)$, with $t_0\le L(\conc)\le t_0+dW$.
\end{enumerate}
Consequently, $R(\conc)/L(\conc)$ strictly increases from $0$ to $\infty$ on $(0,\Mem/\mmass)$, crossing $1$ at a unique point $k_c(\mmass)$ with $g_c'<0$ on $(0,k_c)$ and $g_c'>0$ on $(k_c,\Mem/\mmass)$.
\end{lemma}
\begin{proof}
(i) Writing $A(\conc)=[t_0+d\,D(\conc)]/\conc$, we have $A'(\conc)=-[t_0+d(D(\conc)-\conc D'(\conc))]/\conc^2=-L(\conc)/\conc^2$, while $c$ has derivative $0$; thus $\conc^2 g_c'=R-L$.

(ii) Differentiating $\pi\mu_c=\beta\pi\conc^{\gamma}\Psi(\Mem-\conc\mmass)$ along $C=\Mem-\conc\mmass$ and multiplying by $\conc^{2-1/\beta}=\conc^{1-\gamma}$ gives
\begin{equation}
\label{eq:app-R}
\frac{R(\conc)}{\conc^{1/\beta}}=\beta\Bigl\{\conc\pi'(\conc)\,\Psi(C)+\pi(\conc)\bigl[\gamma\Psi(C)+\mmass\conc\,(-\Psi'(C))\bigr]\Bigr\}.
\end{equation}
By~$(\Pi)$, $\pi>0$ and $\conc\pi'\ge 0$ are non-decreasing. As $\conc$ grows, $C=\Mem-\conc\mmass$ shrinks, so $\Psi(C)$ and $-\Psi'(C)$ strictly increase by Lemma~\ref{lem:app-psi}. Thus every term in Eq.~\eqref{eq:app-R} is non-decreasing and $\pi\gamma\Psi$ strictly increases. As $\conc\to 0^+$, $\pi$ has a finite limit $\pi(0^+)$ and $\conc\pi'(\conc)\to 0$ (otherwise $\int_0^\epsilon\pi'$ would diverge), while $C\to\Mem\in(0,W)$, so $R(\conc)/\conc^{1/\beta}\to\beta\gamma\pi(0^+)\Psi(\Mem)$ and $R(\conc)\to 0$. As $\conc\to(\Mem/\mmass)^-$, $C\to 0^+$ and $\Psi(C)\to\infty$, so both $R/\conc^{1/\beta}$ and $R$ diverge to $\infty$.

(iii) Since $0<Q<W$, $t_0\le L\le t_0+dW$. Using $\conc L'=d\conc Q'=d(-\conc^2 D'')=dN$,
\[
\frac{d}{d\conc}\Bigl(\frac{L(\conc)}{\conc^{1/\beta}}\Bigr)=\frac{\beta\conc L'(\conc)-L(\conc)}{\beta\,\conc^{1/\beta+1}}=\frac{d\bigl[\beta N(\conc)-Q(\conc)\bigr]-t_0}{\beta\,\conc^{1/\beta+1}}.
\]
By Lemma~\ref{lem:app-S}, the numerator is non-positive for all $\conc>0$ if and only if $t_0\ge d\,W\,S(\alpha,\beta)=d\,D_{\min}$.

Combining (ii) and (iii), $R/L=(R/\conc^{1/\beta})/(L/\conc^{1/\beta})$ is continuous, strictly increasing, tends to $0$ as $\conc\to 0^+$ (since $R\to 0$ and $L\ge t_0>0$), and tends to $\infty$ as $\conc\to(\Mem/\mmass)^-$ (since $R\to\infty$ and $L\le t_0+dW$). It therefore crosses $1$ at a unique $k_c(\mmass)$, and (i) gives the signs of $g_c'$ on either side.
\end{proof}

\begin{proof}[Proof of Theorem~\ref{thm:peak}]
Unimodality and existence of the unique minimizer $\kopt(\mmass)=k_c(\mmass)$ follow directly from Lemma~\ref{lem:app-cross}. Setting $R=L$ for constant $\pi$ yields the balance condition
\[
t_0+d\bigl[D(\conc)-\conc D'(\conc)\bigr]=\pi\,X_c(\conc,\Mem-\conc\mmass)\Bigl[\tfrac{1}{\beta}-1+\conc\,\mmass\,\lambda(\Mem-\conc\mmass)\Bigr].
\]
To show that $k_c(\mmass)$ strictly decreases in $\mmass$, take $\mmass_2>\mmass_1>0$ and let $k_2=k_c(\mmass_2)\in(0,\Mem/\mmass_2)\subset(0,\Mem/\mmass_1)$. Increasing $\mmass$ at fixed $\conc=k_2$ decreases $C=\Mem-\conc\mmass$, strictly raising $\Psi(C)$ and $-\Psi'(C)$ (Lemma~\ref{lem:app-psi}) and hence strictly raising $R(k_2;\mmass)$ via Eq.~\eqref{eq:app-R}, while $L(k_2)$ does not depend on $\mmass$. Therefore $R(k_2;\mmass_1)<R(k_2;\mmass_2)=L(k_2)$, so $g_c'(k_2;\mmass_1)<0$. By Lemma~\ref{lem:app-cross}, $k_2<k_c(\mmass_1)$. Over integer batch sizes $1\le\conc\le\Kcap$, strict unimodality implies that $g_c$ is minimized at $1$ if $k_c\le 1$, at $\Kcap$ if $k_c\ge\Kcap$, and in $\{\lfloor k_c\rfloor,\lceil k_c\rceil\}$ otherwise.
\end{proof}

\section{Proof of Theorem~\ref{thm:follow}}
\label{app:follow}

Consider a job of $N$ requests with prompt and output lengths $(P_i,Y_i)_{i=1}^{N}$, where $1\le Y_i\le\Ymax$. While decoding its $j$-th token ($0\le j<Y_i$), request $i$ occupies $\mass_{ij}=s+\kappa(P_i+j)$ memory slots, where $s$ is its fixed per-request state and $\kappa$ is the KV-cache size per token. Let $\Ntok=\sum_{i=1}^N Y_i$, $\xbar=\frac{1}{\Ntok}\sum_{i,j}\mass_{ij}$, and $\mathcal{X}=[\xmin,\xmax]$ be the range of $\mass_{ij}$.

Let $\Sall$ be the set of all feasible schedules (with arbitrary admission, batching, preemption, and lookahead): in step $t$, a schedule $\sched\in\Sall$ decodes one token from each request in a set $B_t$ of size $\conc_t=|B_t|\in[1,\Kcap]$, whose requests hold total memory $\sigma_t=\sum_{(i,j)\in B_t}\mass_{ij}$ and mean memory $\mmass_t=\sigma_t/\conc_t$, while allocating cache capacity $C_t\in[\Cmin,\Mem-\sigma_t]$. Every token is decoded once in request order, and the job's model decode time is $T(\sched)=\sum_t\tau(\conc_t,C_t)$.

The proof relies only on three properties: $\tau(\conc,C)$ is non-increasing in $C$ (Lemma~\ref{lem:app-misslaw}), every step takes at least $t_0>0$, and the largest request fits alone ($\xmax\le\Mem-\Cmin$). For $\mass\in\mathcal{X}$, define the feasible integer batch sizes $\mathcal{K}(\mass)=\{\conc\in\mathbb{N}:1\le\conc\le\Kcap,\ \Mem-\conc\mass\ge\Cmin\}$ and the peak per-token cost $\gstar(\mass)=\min_{\conc\in\mathcal{K}(\mass)}g(\conc;\mass)$, with smallest minimizer $\kopt(\mass)$. Because $t_0/\Kcap\le\gstar(\mass)\le g(1;\xmax)$ on $\mathcal{X}$, the largest convex function $\glo$ below $\gstar$ and the smallest concave function $\gup$ above $\gstar$ exist on $\mathcal{X}$, with $\glo\ge t_0/\Kcap>0$. Define the offline optimum $\Topt=\inf_{\sched\in\Sall}T(\sched)$, the \emph{time at the peak} $P(\sched)=\sum_t\conc_t\,\gstar(\mmass_t)$, and the \emph{off-peak loss} $\Delta(\sched)=T(\sched)-P(\sched)$.

A schedule \emph{follows the peak} (taking total time $\Tpeak$) if it lends all free GPU memory to the expert cache ($C_t=\Mem-\sigma_t$) and runs at a minimizer $\conc_t\in\arg\min_{\conc\in\mathcal{K}(\mmass_t)}g(\conc;\mmass_t)$ whenever at least $\kopt(\mmass_t)$ unfinished requests remain, and otherwise runs all remaining unfinished requests together.

\begin{lemma}[Request-memory conservation]
\label{lem:app-inv}
For every schedule $\sched\in\Sall$, $\sum_t\conc_t=\Ntok$ and $\sum_t\conc_t\,\mmass_t=\Ntok\,\xbar$.
\end{lemma}
\begin{proof}
Each token $(i,j)$ is decoded in exactly one step, so $\sum_t\conc_t=\Ntok$. Its memory footprint $\mass_{ij}$ depends only on $(i,j)$ and not on the schedule, so $\sum_t\conc_t\mmass_t=\sum_t\sigma_t=\sum_{i,j}\mass_{ij}=\Ntok\xbar$.
\end{proof}

\begin{proposition}[Whole-job envelope bound]
\label{prop:app-follow}
For every schedule $\sched\in\Sall$:
\begin{enumerate}\setlength{\itemsep}{1pt}\setlength{\topsep}{2pt}
\item[(a)] $\Delta(\sched)\ge 0$. If $C_t=\Mem-\sigma_t$ in every step, then $\Delta(\sched)=\sum_t\conc_t\,[g(\conc_t;\mmass_t)-\gstar(\mmass_t)]$;
\item[(b)] $\Ntok\,\glo(\xbar)\le P(\sched)\le\Ntok\,\gup(\xbar)$;
\item[(c)] $\Topt\ge\Ntok\,\glo(\xbar)$ and $T(\sched)\le(1+\epsmix)\,\Topt+\Delta(\sched)$, where $\epsmix=\gup(\xbar)/\glo(\xbar)-1\le\gstar(\xmax)/\gstar(\xmin)-1$.
\end{enumerate}
\end{proposition}
\begin{proof}
\emph{(a)} In step $t$, $\mmass_t\in\mathcal{X}$ and $\conc_t\in\mathcal{K}(\mmass_t)$. Since $\tau(\conc_t,\cdot)$ is non-increasing,
\[
\tau(\conc_t,C_t)\ge\tau(\conc_t,\Mem-\sigma_t)=\conc_t\,g(\conc_t;\mmass_t)\ge\conc_t\,\gstar(\mmass_t).
\]
Summing over $t$ gives $T(\sched)\ge P(\sched)$, i.e., $\Delta(\sched)\ge 0$, with equality in the first step whenever $C_t=\Mem-\sigma_t$.

\emph{(b)} Set $w_t=\conc_t/\Ntok$. By Lemma~\ref{lem:app-inv}, $\sum_t w_t=1$ and $\sum_t w_t\mmass_t=\xbar$. Because $\glo\le\gstar\le\gup$ with $\glo$ convex and $\gup$ concave on $\mathcal{X}$, Jensen's inequality gives
\[
\glo(\xbar)\le\sum_t w_t\glo(\mmass_t)\le\sum_t w_t\gstar(\mmass_t)\le\sum_t w_t\gup(\mmass_t)\le\gup(\xbar).
\]
Multiplying by $\Ntok$ yields~(b).

\emph{(c)} From~(a) and~(b), $T(\sched)\ge P(\sched)\ge\Ntok\glo(\xbar)$ for every $\sched\in\Sall$, so $\Topt\ge\Ntok\glo(\xbar)$. Hence
\begin{align*}
T(\sched)=P(\sched)+\Delta(\sched)&\le\Ntok\,\gup(\xbar)+\Delta(\sched)\\
&=(1+\epsmix)\,\Ntok\,\glo(\xbar)+\Delta(\sched)\\
&\le(1+\epsmix)\,\Topt+\Delta(\sched).
\end{align*}
Finally, $\gstar(\mass)$ is non-decreasing in $\mass$ (each $g(\conc;\cdot)$ is non-decreasing by Lemma~\ref{lem:app-misslaw} and $\mathcal{K}(\mass)$ shrinks as $\mass$ grows), so the constants $\gstar(\xmin)\le\glo(\xbar)$ and $\gstar(\xmax)\ge\gup(\xbar)$ bound $\epsmix\le\gstar(\xmax)/\gstar(\xmin)-1$.
\end{proof}

\begin{proof}[Proof of Theorem~\ref{thm:follow}]
For a peak-following schedule, Proposition~\ref{prop:app-follow}(a) implies that only steps with fewer unfinished requests than $\kopt(\mmass_t)$ contribute to $\Delta$. Each such tail step runs fewer than $\Kcap$ requests with cache at least $\Cmin$, taking at most $\bar\tau=\max_{\conc<\Kcap}\tau(\conc,\Cmin)$, and decodes one token from every unfinished request, reducing the maximum remaining output length by~$1$. There are therefore at most $\Ymax$ such steps, giving $\Delta\le\Ymax\bar\tau$ independently of $N$. Since every step decodes at most $\Kcap$ tokens and takes at least $t_0$, and $\Ntok\ge N$, we have $\Topt\ge N t_0/\Kcap$. Applying Proposition~\ref{prop:app-follow}(c) and dividing by $\Topt$ gives
\[
\frac{\Tpeak}{\Topt}\le 1+\epsmix+\frac{\Ymax\,\bar\tau\,\Kcap}{N\,t_0}\le 1+\epsmix+\delta
\]
whenever $N\ge\Ymax\,\bar\tau\,\Kcap/(\delta\,t_0)$. When requests arrive over time, Proposition~\ref{prop:app-follow}(c) still applies (with any underfilled steps counted in $\Delta(\sched)$), and the bound $1+\epsmix+\delta$ holds whenever requests stay queued until the final drain.
\end{proof}

Across the six scheduling-evaluation settings in \S\ref{sec:eval-policies} (UD-IQ3\_XXS on RTX~4090 and RTX~A6000; UD-IQ2\_XS on RTX~5090), the model's mixing gap $\epsmix$ is small:
\begin{center}\small
\begin{tabular}{@{}lccc@{}}
\toprule
 & RTX~4090 & RTX~5090 & RTX~A6000\\
\midrule
ShareGPT & 0.302\% & 0.056\% & 0.272\%\\
Coding agent & 0.075\% & 0.899\% & 0.251\%\\
\bottomrule
\end{tabular}
\end{center}

\section{Online Learner Details and Offline LP}
\label{app:learner}

\subsection{Online Concurrency Learner}
\label{app:learner-spec}

In all runs of Algorithm~\ref{alg:learner}, each steady round counts $S=\OnlsS$ decode steps (excluding initial cache warm-up and steps in which the running batch differs from the target), the probe rate is $\varepsilon=\OnlsEps$, and Phase~1 runs $m=2$ initialization rounds.
Let $\mass(P_1)$ be the memory of the first queued request. The first initialization round sets $\conc_1=\lfloor\Mem/(2r+\mass(P_1))\rfloor$ (clamped to $[2,\Kcap]$ and to memory feasibility), leaving at least $2r$ cache slots per request; the second round runs $\conc_2=\max(1,\lfloor\conc_1/2\rfloor)$.

For each batch size $\conc$, the learner accumulates total counted steps, sum of cache capacities, and sum of misses across rounds into one step-weighted summary point $(\conc,\bar{C},\bar{X})$.
Parameters $(\hat{\alpha},\hat{\beta})$ are fitted within bounded ranges by minimizing the step-weighted squared log-error between predicted misses (Model~\ref{model:miss}) and observed mean misses over all measured batches (those with at least $S$ counted steps).
In Phase~2, the target $\hat{\conc}$ minimizes $\hat{g}(\cdot;\mmass)$ over feasible batch sizes within $[\conc_{\min}-1,\conc_{\max}+1]$, where $[\conc_{\min},\conc_{\max}]$ spans the measured batches; with probability $\varepsilon$, a probe round instead runs a feasible neighbor in $\{\hat{\conc}-1,\hat{\conc}+1\}$. Whenever the running batch is below target, the scheduler resumes paused requests before admitting queued requests, subject to the cache floor $\Cmin$.

\begin{proposition}[Convergence and probing overhead]
\label{prop:app-onls}
Under the conditions of Theorem~\ref{thm:peak}, suppose the fitted miss model matches the true law, running requests have constant mean memory $\mmass$ with room for $\kopt(\mmass)+1$ requests, and the queue is non-empty, where $\kopt$ is the best integer batch size. After the two initialization rounds and at most $|\kopt-\conc_1|+1$ non-probe rounds, every non-probe round targets $\kopt$, and the steady-state expected per-token cost per round is
\[
g(\kopt)+\frac{\varepsilon}{2}\bigl[g(\kopt-1)+g(\kopt+1)-2\,g(\kopt)\bigr].
\]
\end{proposition}
\begin{proof}
With an exact fit, $\hat{g}=g$ is unimodal (Theorem~\ref{thm:peak}), so on any contiguous integer interval its minimizer is the point nearest to $\kopt$. The two initialization rounds measure $\lfloor\conc_1/2\rfloor$ and $\conc_1$. While $\kopt$ lies outside the measured interval $[\conc_{\min},\conc_{\max}]$, bounded stepping selects the endpoint one step closer to $\kopt$, extending the measured interval by $1$ on each non-probe round (and probe rounds never shrink it). Since the initial distance from $[\lfloor\conc_1/2\rfloor,\conc_1]$ to $\kopt$ is at most $|\kopt-\conc_1|$, the target reaches $\kopt$ within at most $|\kopt-\conc_1|+1$ non-probe rounds. Thereafter, each round runs $\kopt$ with probability $1-\varepsilon$ and $\kopt\pm 1$ with probability $\varepsilon/2$ each, giving the stated expected cost.
\end{proof}

\subsection{Offline Whole-Job Scheduling LP}
\label{app:lp}

The two offline baselines in \S\ref{sec:eval-policies} solve 0--1 integer linear programs (ILPs) using Gurobi over the full job with known prompt and output lengths $(P_i,Y_i)_{i=1}^{N}$. Even without expert-cache contention, scheduling variable-length LLM requests under a KV-cache budget is NP-hard~\cite{wang2025llm}.

For \emph{Best (routing known)}, let $\mathcal{W}_{ij}$ be the set of $r$ experts activated by token $(i,j)$, and index steps $t=1,\dots,\Ntok$. Introduce binary variables $a_{ijt}$ (token $(i,j)$ decodes in step $t$), $u_{wt}$ (step $t$ uses expert $w$), $z_{wt}$ (expert $w$ is cached at the start of step $t$), $f_{wt}$ (step $t$ misses expert $w$), and $b_t$ (step $t$ is active). Minimizing total step time Eq.~\eqref{eq:app-step-full} over all steps gives:
\begin{equation}
\label{eq:app-lp}
\begin{array}{@{}r@{\ }l@{\;\;}l@{}}
\min & \sum_t\bigl[t_0\,b_t+c\sum_{i,j}a_{ijt}+d\sum_w u_{wt}+\pi\sum_w f_{wt}\bigr] & \\[2pt]
\text{s.t.} & \sum_t a_{ijt}=1 & \text{(a)}\\
& \sum_t t\,a_{i,j+1,t}\ \ge\ \sum_t t\,a_{ijt}+1 & \text{(b)}\\
& u_{wt}\ge a_{ijt}\quad (w\in\mathcal{W}_{ij}) & \text{(c)}\\
& f_{wt}\ge u_{wt}-z_{wt} & \text{(d)}\\
& z_{w,t+1}\le z_{wt}+u_{wt},\quad z_{w1}=0 & \text{(e)}\\
& \sum_w z_{wt}+\sum_{i,j}\mass_{ij}\,a_{ijt}\le\Mem & \text{(f)}\\
& \sum_{i,j}\mass_{ij}\,a_{ijt}\le\Mem-\Cmin & \text{(g)}\\
& \sum_{i,j}a_{ijt}\le\Kcap\,b_t & \text{(h)}
\end{array}
\end{equation}
for all $(i,j)$, $w$, and $t$ (with $j+1<Y_i$ in~(b)). Constraints~(a)--(b) decode each token once in request order; (c)--(e) track active, missed, and cached experts; (f)--(h) enforce shared GPU memory, the cache floor $\Cmin$, and the batch cap $\Kcap$. Whereas Eq.~\eqref{eq:app-lp} also optimizes cache residency via $z_{wt}$, \emph{Best (routing known)} in \S\ref{sec:eval-policies} fixes cache replacement to the engine's LRU policy on recorded routes and solves only for request admission, while \emph{Best (routing unknown)} prices misses with Model~\ref{model:miss} under each workload's fitted $(\alpha,\beta)$; both schedules are verified by replay and executed on real hardware.

\raggedend

%% file: main.bbl
\begin{thebibliography}{63}
\providecommand{\natexlab}[1]{#1}
\providecommand{\url}[1]{\texttt{#1}}
\expandafter\ifx\csname urlstyle\endcsname\relax
  \providecommand{\doi}[1]{doi: #1}\else
  \providecommand{\doi}{doi: \begingroup \urlstyle{rm}\Url}\fi

\bibitem[{Abelsoft Co., Ltd.}()]{abelsoft-openclaw}
{Abelsoft Co., Ltd.}
\newblock Building an overnight automated processing platform with {OpenClaw}
  and a local {LLM}.
\newblock Case study.
  \url{https://www.abelsoft.co.jp/case-studies/openclaw-local-llm-night-batch}.
\newblock In Japanese. Publication date not stated. Accessed December 1, 2026.

\bibitem[Aho et~al.(1971)Aho, Denning, and Ullman]{aho1971principles}
Alfred~V. Aho, Peter~J. Denning, and Jeffrey~D. Ullman.
\newblock Principles of optimal page replacement.
\newblock \emph{Journal of the ACM}, 18\penalty0 (1):\penalty0 80--93, 1971.

\bibitem[{Anthropic}()]{claude-code-parallel-agents}
{Anthropic}.
\newblock {Claude Code}: Run agents in parallel.
\newblock \url{https://code.claude.com/docs/en/agents}.
\newblock Documentation. Accessed December 8, 2026.

\bibitem[Ao et~al.(2025)Ao, Luo, Simchi-Levi, and Wang]{ao2025optimizing}
Ruicheng Ao, Gan Luo, David Simchi-Levi, and Xinshang Wang.
\newblock Optimizing {LLM} inference: Fluid-guided online scheduling with
  memory constraints.
\newblock \emph{arXiv preprint arXiv:2504.11320}, 2025.

\bibitem[Arpaci-Dusseau and Arpaci-Dusseau(2023)]{arpacidusseau2023ostep}
Remzi~H. Arpaci-Dusseau and Andrea~C. Arpaci-Dusseau.
\newblock \emph{{Operating Systems: Three Easy Pieces}}.
\newblock Arpaci-Dusseau Books, November 2023.
\newblock Version 1.10. \url{https://pages.cs.wisc.edu/~remzi/OSTEP/}.

\bibitem[Badertdinov et~al.(2025)Badertdinov, Golubev, Nekrashevich, Shevtsov,
  Karasik, Andriushchenko, Trofimova, Litvintseva, and
  Yangel]{badertdinov2025swerebench}
Ibragim Badertdinov, Alexander Golubev, Maksim Nekrashevich, Anton Shevtsov,
  Simon Karasik, Andrei Andriushchenko, Maria Trofimova, Daria Litvintseva, and
  Boris Yangel.
\newblock {SWE}-rebench: An automated pipeline for task collection and
  decontaminated evaluation of software engineering agents.
\newblock In \emph{Advances in Neural Information Processing Systems},
  volume~38. Curran Associates, Inc., 2025.
\newblock \doi{10.52202/085713-0788}.
\newblock URL
  \url{https://proceedings.neurips.cc/paper_files/paper/2025/hash/21bec6ace947b1b58967b945c8ac0f10-Abstract-Datasets_and_Benchmarks_Track.html}.

\bibitem[Bhide(2026)]{bhide2026whileone}
Akshay Bhide.
\newblock We built our own {ChatGPT} style inference on a single desktop {GPU}.
\newblock Whileone Techsoft.
  \url{https://www.whileone.in/post/we-built-our-own-chatgpt-style-inference-on-a-single-desktop-gpu},
  October 2026.
\newblock Published October 21, 2026. Accessed December 1, 2026.

\bibitem[Cao et~al.(2025)Cao, Liu, Griggs, Schafhalter, Liu, Sheng, Gonzalez,
  Zaharia, and Stoica]{cao2025moe}
Shiyi Cao, Shu Liu, Tyler Griggs, Peter Schafhalter, Xiaoxuan Liu, Ying Sheng,
  Joseph~E. Gonzalez, Matei Zaharia, and Ion Stoica.
\newblock {MoE-Lightning: High-Throughput MoE Inference on Memory-constrained
  GPUs}.
\newblock In \emph{Proceedings of the 30th ACM International Conference on
  Architectural Support for Programming Languages and Operating Systems, Volume
  1}, pages 715--730. ACM, 2025.
\newblock \doi{10.1145/3669940.3707267}.
\newblock URL \url{https://doi.org/10.1145/3669940.3707267}.

\bibitem[Che et~al.(2002)Che, Tung, and Wang]{che2002hierarchical}
Hao Che, Ye~Tung, and Zhijun Wang.
\newblock Hierarchical {Web} caching systems: Modeling, design and experimental
  results.
\newblock \emph{IEEE Journal on Selected Areas in Communications}, 20\penalty0
  (7):\penalty0 1305--1314, 2002.
\newblock \doi{10.1109/JSAC.2002.801752}.

\bibitem[Chen et~al.(2025)Chen, Xie, Zhang, Tang, Wang, Dong, Chen, Yuan, Lin,
  Qiu, Zhu, Ou, Liao, Chen, Ai, Wu, and Zhang]{chen2025ktransformers}
Hongtao Chen, Weiyu Xie, Boxin Zhang, Jingqi Tang, Jiahao Wang, Jianwei Dong,
  Shaoyuan Chen, Ziwei Yuan, Chen Lin, Chengyu Qiu, Yuening Zhu, Qingliang Ou,
  Jiaqi Liao, Xianglin Chen, Zhiyuan Ai, Yongwei Wu, and Mingxing Zhang.
\newblock {KTransformers: Unleashing the Full Potential of CPU/GPU Hybrid
  Inference for MoE Models}.
\newblock In \emph{Proceedings of the ACM SIGOPS 31st Symposium on Operating
  Systems Principles}, pages 1014--1029. ACM, 2025.
\newblock \doi{10.1145/3731569.3764843}.
\newblock URL \url{https://doi.org/10.1145/3731569.3764843}.

\bibitem[Chen et~al.(2026)Chen, Ye, Tang, Sun, Tian, Wang, Li, Wen, Han, and
  Zhang]{chen2026concur}
Qiaoling Chen, Zhisheng Ye, Tian Tang, Peng Sun, Boyu Tian, Guoteng Wang,
  Shenggui Li, Yonggang Wen, Zhenhua Han, and Tianwei Zhang.
\newblock {CONCUR}: High-throughput agentic batch inference of {LLM} via
  congestion-based concurrency control.
\newblock In \emph{Proceedings of the 43rd International Conference on Machine
  Learning}, volume 306 of \emph{Proceedings of Machine Learning Research},
  pages 17881--17891. PMLR, 2026.
\newblock URL \url{https://proceedings.mlr.press/v306/chen26fs.html}.

\bibitem[Denning and Schwartz(1972)]{denning1972properties}
Peter~J. Denning and Stuart~C. Schwartz.
\newblock Properties of the working-set model.
\newblock \emph{Communications of the ACM}, 15\penalty0 (3):\penalty0 191--198,
  1972.
\newblock \doi{10.1145/361268.361281}.

\bibitem[Efron and Thisted(1976)]{efron1976estimating}
Bradley Efron and Ronald Thisted.
\newblock Estimating the number of unseen species: How many words did
  {Shakespeare} know?
\newblock \emph{Biometrika}, 63\penalty0 (3):\penalty0 435--447, 1976.
\newblock \doi{10.1093/biomet/63.3.435}.

\bibitem[Fagin(1977)]{fagin1977asymptotic}
Ronald Fagin.
\newblock Asymptotic miss ratios over independent references.
\newblock \emph{Journal of Computer and System Sciences}, 14\penalty0
  (2):\penalty0 222--250, 1977.

\bibitem[Fang et~al.(2025)Fang, Huang, Hong, Lyu, Chen, Yu, Yu, and
  Zheng]{fang2025klotski}
Zhiyuan Fang, Yuegui Huang, Zicong Hong, Yufeng Lyu, Wuhui Chen, Yue Yu, Fan
  Yu, and Zibin Zheng.
\newblock {Klotski: Efficient Mixture-of-Expert Inference via Expert-Aware
  Multi-Batch Pipeline}.
\newblock In \emph{Proceedings of the 30th ACM International Conference on
  Architectural Support for Programming Languages and Operating Systems, Volume
  2}, pages 574--588. ACM, 2025.
\newblock \doi{10.1145/3676641.3716261}.
\newblock URL \url{https://doi.org/10.1145/3676641.3716261}.

\bibitem[Fang et~al.(2026)Fang, Li, Zhong, Wang, Zhu, Ni, Hong, Chen, and
  Zheng]{fang2026rimuru}
Zhiyuan Fang, Dingyang Li, Jianfeng Zhong, Bin Wang, Weixi Zhu, Cunshu Ni,
  Zicong Hong, Wuhui Chen, and Zibin Zheng.
\newblock {Rimuru}: Unified memory management for modern {LLM} serving via
  elastic expert offloading.
\newblock \emph{arXiv preprint arXiv:2610.40305}, 2026.

\bibitem[Feng et~al.(2026)Feng, Yang, and Zhang]{feng2026competitive}
Yiding Feng, Zonghan Yang, and Yuhao Zhang.
\newblock Competitive non-clairvoyant {KV}-cache scheduling for {LLM}
  inference.
\newblock \emph{arXiv preprint arXiv:2601.22996}, 2026.
\newblock Accepted at WINE 2026.

\bibitem[Fisher et~al.(1943)Fisher, Corbet, and Williams]{fisher1943relation}
Ronald~A. Fisher, A.~Steven Corbet, and Carrington~B. Williams.
\newblock The relation between the number of species and the number of
  individuals in a random sample of an animal population.
\newblock \emph{Journal of Animal Ecology}, 12\penalty0 (1):\penalty0 42--58,
  1943.
\newblock \doi{10.2307/1411}.

\bibitem[{FlashML}(2026)]{freetoken-code}
{FlashML}.
\newblock {FreeToken}.
\newblock GitHub repository,
  \url{https://github.com/FlashML-org/FreeToken/tree/v0.2.2}, 2026.
\newblock Version 0.2.2. Accessed December 3, 2026.

\bibitem[Fricker et~al.(2012)Fricker, Robert, and
  Roberts]{fricker2012versatile}
Christine Fricker, Philippe Robert, and James Roberts.
\newblock A versatile and accurate approximation for {LRU} cache performance.
\newblock In \emph{Proceedings of the 24th International Teletraffic Congress
  (ITC 24)}, pages 1--8, 2012.

\bibitem[Geng and Neubig(2026)]{geng2026effective}
Jiayi Geng and Graham Neubig.
\newblock {Effective Strategies for Asynchronous Software Engineering Agents}.
\newblock In \emph{Third Conference on Language Modeling}, 2026.
\newblock URL \url{https://openreview.net/forum?id=hzLHgYQkNU}.

\bibitem[Hei{\ss} and Wagner(1991)]{heiss1991adaptive}
Hans-Ulrich Hei{\ss} and Roger Wagner.
\newblock {Adaptive Load Control in Transaction Processing Systems}.
\newblock In \emph{Proceedings of the 17th International Conference on Very
  Large Data Bases (VLDB '91)}, pages 47--54. Morgan Kaufmann, 1991.

\bibitem[Huang et~al.(2024)Huang, Ardalani, Sun, Ke, Lee, Bhosale, Wu, and
  Lee]{huang2024toward}
Haiyang Huang, Newsha Ardalani, Anna Sun, Liu Ke, Hsien-Hsin~S. Lee, Shruti
  Bhosale, Carole-Jean Wu, and Benjamin Lee.
\newblock Toward efficient inference for mixture of experts.
\newblock In \emph{Advances in Neural Information Processing Systems},
  volume~37, 2024.

\bibitem[Jacobson(1988)]{jacobson1988congestion}
Van Jacobson.
\newblock {Congestion Avoidance and Control}.
\newblock In \emph{Symposium Proceedings on Communications Architectures and
  Protocols (SIGCOMM '88)}, pages 314--329. ACM, 1988.
\newblock \doi{10.1145/52324.52356}.

\bibitem[Jaillet et~al.(2025)Jaillet, Jiang, Mellou, Molinaro, Podimata, and
  Zhou]{jaillet2025online}
Patrick Jaillet, Jiashuo Jiang, Konstantina Mellou, Marco Molinaro, Chara
  Podimata, and Zijie Zhou.
\newblock Online scheduling for {LLM} inference with {KV} cache constraints.
\newblock \emph{arXiv preprint arXiv:2502.07115}, 2025.

\bibitem[Kim et~al.(2026)Kim, Kwon, Min, Kim, and Zhao]{kim2026vamp}
Jinpyo Kim, Mingi Kwon, Younghoon Min, Jongryool Kim, and Jishen Zhao.
\newblock Dynamic {HBM} repartitioning for multi-turn {MoE} serving.
\newblock \emph{arXiv preprint arXiv:2609.13537}, 2026.

\bibitem[Kwon et~al.(2023)Kwon, Li, Zhuang, Sheng, Zheng, Yu, Gonzalez, Zhang,
  and Stoica]{kwon2023pagedattention}
Woosuk Kwon, Zhuohan Li, Siyuan Zhuang, Ying Sheng, Lianmin Zheng, Cody~Hao Yu,
  Joseph~E. Gonzalez, Hao Zhang, and Ion Stoica.
\newblock Efficient memory management for large language model serving with
  {PagedAttention}.
\newblock In \emph{Proceedings of the 29th Symposium on Operating Systems
  Principles}, pages 611--626, 2023.

\bibitem[Lee et~al.(2024)Lee, Lee, Seo, and Sim]{lee2024infinigen}
Wonbeom Lee, Jungi Lee, Junghwan Seo, and Jaewoong Sim.
\newblock {InfiniGen: Efficient Generative Inference of Large Language Models
  with Dynamic KV Cache Management}.
\newblock In \emph{18th USENIX Symposium on Operating Systems Design and
  Implementation (OSDI 24)}, pages 155--172. USENIX Association, 2024.
\newblock URL \url{https://www.usenix.org/conference/osdi24/presentation/lee}.

\bibitem[Leviathan et~al.(2023)Leviathan, Kalman, and
  Matias]{leviathan2023speculative}
Yaniv Leviathan, Matan Kalman, and Yossi Matias.
\newblock {Fast Inference from Transformers via Speculative Decoding}.
\newblock In \emph{Proceedings of the 40th International Conference on Machine
  Learning}, volume 202 of \emph{Proceedings of Machine Learning Research},
  pages 19274--19286. PMLR, 2023.
\newblock URL \url{https://proceedings.mlr.press/v202/leviathan23a.html}.

\bibitem[Li et~al.(2023)Li, Jiang, Zhu, Wang, and Xu]{li2023lina}
Jiamin Li, Yimin Jiang, Yibo Zhu, Cong Wang, and Hong Xu.
\newblock Accelerating distributed {MoE} training and inference with {Lina}.
\newblock In \emph{2023 USENIX Annual Technical Conference (USENIX ATC 23)},
  pages 945--959. USENIX Association, 2023.

\bibitem[Liu et~al.(2026)Liu, He, Jiang, Wang, Zhao, Zhang, and
  Lee]{liu2026fluxmoe}
Qingxiu Liu, Yongchao He, Runhan Jiang, Zion Wang, Bohan Zhao, Mi~Zhang, and
  Patrick P.~C. Lee.
\newblock {FluxMoE}: Decoupling expert residency for high-performance {MoE}
  serving.
\newblock \emph{arXiv preprint arXiv:2604.02715}, 2026.

\bibitem[{llama.cpp Contributors}(2026)]{llamacpp-moecache}
{llama.cpp Contributors}.
\newblock {llama.cpp}: {LLM} inference in {C/C++}.
\newblock GitHub repository,
  \url{https://github.com/ggml-org/llama.cpp/tree/b12590}, 2026.
\newblock Release b12590. Accessed December 3, 2026.

\bibitem[Lu et~al.(2026)Lu, Zhou, Lin, and Ustiugov]{lu2026cache}
Chengzhi Lu, Boxi Zhou, Yanying Lin, and Dmitrii Ustiugov.
\newblock When cache pressure becomes a trap: Metastability in agent serving.
\newblock \emph{arXiv preprint arXiv:2611.02543}, 2026.

\bibitem[{Mini-SGLang Contributors}()]{mini-sglang}
{Mini-SGLang Contributors}.
\newblock {Mini-SGLang}.
\newblock GitHub repository, \url{https://github.com/sgl-project/mini-sglang}.
\newblock Accessed December 1, 2026.

\bibitem[{Niko1221 and Strata Contributors}(2026)]{strata-batching}
{Niko1221 and Strata Contributors}.
\newblock {Strata}.
\newblock GitHub repository,
  \url{https://github.com/Niko1221/Strata/tree/v0.2.11}, 2026.
\newblock Version 0.2.11. Accessed December 3, 2026.

\bibitem[{NVIDIA}()]{nvidia-cuda-vmm}
{NVIDIA}.
\newblock {CUDA Programming Guide}: Virtual memory management.
\newblock
  \url{https://docs.nvidia.com/cuda/cuda-programming-guide/04-special-topics/virtual-memory-management.html}.
\newblock Accessed November 19, 2026.

\bibitem[{Ollama}(2026)]{ollama}
{Ollama}.
\newblock {Ollama}.
\newblock GitHub repository,
  \url{https://github.com/ollama/ollama/tree/v0.40.16}, 2026.
\newblock Version 0.40.16. Official FAQ: \url{https://docs.ollama.com/faq}.
  Accessed December 3, 2026.

\bibitem[{OpenAI}()]{codex-subagents}
{OpenAI}.
\newblock {Codex}: Subagents.
\newblock \url{https://developers.openai.com/codex/subagents}.
\newblock Documentation. Accessed December 8, 2026.

\bibitem[Pang et~al.(2025)Pang, Li, and Wang]{pang2025dynamic}
Bowen Pang, Kai Li, and Feifan Wang.
\newblock Optimizing {LLM} inference throughput via memory-aware and
  {SLA}-constrained dynamic batching.
\newblock \emph{arXiv preprint arXiv:2503.05248}, 2025.

\bibitem[Prabhu et~al.(2025)Prabhu, Nayak, Mohan, Ramjee, and
  Panwar]{prabhu2025vattention}
Ramya Prabhu, Ajay Nayak, Jayashree Mohan, Ramachandran Ramjee, and Ashish
  Panwar.
\newblock {vAttention}: Dynamic memory management for serving {LLMs} without
  {PagedAttention}.
\newblock In \emph{Proceedings of the 30th ACM International Conference on
  Architectural Support for Programming Languages and Operating Systems (ASPLOS
  '25)}, pages 1133--1150. ACM, 2025.

\bibitem[{Qwen}()]{qwen38-flash-next}
{Qwen}.
\newblock {Qwen3.8-Flash-Next}.
\newblock Model card, \url{https://huggingface.co/Qwen/Qwen3.8-Flash-Next}.
\newblock Accessed November 30, 2026.

\bibitem[{ShareGPT Contributors}()]{sharegpt}
{ShareGPT Contributors}.
\newblock {ShareGPT}.
\newblock GitHub repository, \url{https://github.com/domeccleston/sharegpt}.
\newblock Accessed December 1, 2026.

\bibitem[Sheng et~al.(2023)Sheng, Zheng, Yuan, Li, Ryabinin, Chen, Liang,
  R{\'e}, Stoica, and Zhang]{sheng2023flexgen}
Ying Sheng, Lianmin Zheng, Binhang Yuan, Zhuohan Li, Max Ryabinin, Beidi Chen,
  Percy Liang, Christopher R{\'e}, Ion Stoica, and Ce~Zhang.
\newblock {FlexGen: High-Throughput Generative Inference of Large Language
  Models with a Single GPU}.
\newblock In \emph{Proceedings of the 40th International Conference on Machine
  Learning}, volume 202 of \emph{Proceedings of Machine Learning Research},
  pages 31094--31116. PMLR, 2023.
\newblock URL \url{https://proceedings.mlr.press/v202/sheng23a.html}.

\bibitem[Sun et~al.(2024)Sun, Huang, Zhao, Xiao, Zhang, Li, and
  Lin]{sun2024llumnix}
Biao Sun, Ziming Huang, Hanyu Zhao, Wencong Xiao, Xinyi Zhang, Yong Li, and Wei
  Lin.
\newblock Llumnix: Dynamic scheduling for large language model serving.
\newblock In \emph{18th USENIX symposium on operating systems design and
  implementation (OSDI 24)}, pages 173--191, 2024.

\bibitem[Tang et~al.(2024)Tang, Zhao, Zhu, Xiao, Kasikci, and
  Han]{tang2024quest}
Jiaming Tang, Yilong Zhao, Kan Zhu, Guangxuan Xiao, Baris Kasikci, and Song
  Han.
\newblock {QUEST: Query-Aware Sparsity for Efficient Long-Context LLM
  Inference}.
\newblock In \emph{Proceedings of the 41st International Conference on Machine
  Learning}, volume 235 of \emph{Proceedings of Machine Learning Research},
  pages 47901--47911. PMLR, 2024.
\newblock URL \url{https://proceedings.mlr.press/v235/tang24l.html}.

\bibitem[Ulea(2026)]{ulea2026hermes}
Radu Ulea.
\newblock A local {AI} agent on {ClickUp}: The 5 tasks {Hermes} does for us,
  and the 3 we keep human.
\newblock AR Digital.
  \url{https://www.ardigital.eu/en/local-ai-agent-clickup-hermes/}, September
  2026.
\newblock Published September 11, 2026. Accessed December 1, 2026.

\bibitem[Wang et~al.(2025{\natexlab{a}})Wang, Ye, and Zhou]{wang2025llm}
Meixuan Wang, Yinyu Ye, and Zijie Zhou.
\newblock {LLM} serving optimization with variable prefill and decode lengths.
\newblock \emph{arXiv preprint arXiv:2508.06133}, 2025{\natexlab{a}}.

\bibitem[Wang et~al.(2026{\natexlab{a}})Wang, Hou, Ji, Qu, and
  Zhang]{wang2026achieving}
Wenxin Wang, Yule Hou, Yu~Ji, Peng Qu, and Youhui Zhang.
\newblock Achieving {Cloud-Grade} {SLOs} for local {Mixture-of-Experts}
  inference through {CPU--GPU} hybrid design.
\newblock In \emph{20th USENIX Symposium on Operating Systems Design and
  Implementation (OSDI 26)}, pages 1089--1106, 2026{\natexlab{a}}.

\bibitem[Wang et~al.(2026{\natexlab{b}})Wang, Yang, Xu, Ye, Wang, Zhou, Chen,
  Li, Zhuo, and Chen]{wang2026tideway}
Yifei Wang, Tsun-yu Yang, Yechen Xu, Hancheng Ye, Qinsi Wang, Baijun Zhou,
  Tingjun Chen, Hai Li, Danyang Zhuo, and Yiran Chen.
\newblock {Tideway}: Phase-aware tiered memory management for {MoE} inference
  on consumer devices.
\newblock \emph{arXiv preprint arXiv:2611.14848}, 2026{\natexlab{b}}.

\bibitem[Wang et~al.(2025{\natexlab{b}})Wang, Zhang, Zhou, Wang, Zhou, Jiang,
  Cai, Huan, Gu, Zhong, and Tian]{wang2025accelerating}
Zhibin Wang, Zhonghui Zhang, Yuhang Zhou, Zibo Wang, Mo~Zhou, Peng Jiang,
  Weilin Cai, Chengying Huan, Rong Gu, Sheng Zhong, and Chen Tian.
\newblock {Accelerating Mixture-of-Experts Inference by Hiding Offloading
  Latency with Speculative Decoding}.
\newblock \emph{arXiv preprint arXiv:2508.21706}, 2025{\natexlab{b}}.

\bibitem[{WorldBuild Bench Contributors}()]{worldbuild-bench}
{WorldBuild Bench Contributors}.
\newblock {WorldBuild Bench}.
\newblock GitHub repository, \url{https://github.com/sebnado/worldbuild-bench}.
\newblock Accessed December 1, 2026.

\bibitem[Xu et~al.(2025)Xu, Xue, Lu, Jackson, and Mai]{xu2025moe}
Tairan Xu, Leyang Xue, Zhan Lu, Adrian Jackson, and Luo Mai.
\newblock {MoE-Gen: High-Throughput MoE Inference on a Single GPU with
  Module-Based Batching}.
\newblock \emph{arXiv preprint arXiv:2503.09716}, 2025.

\bibitem[Yang et~al.(2026{\natexlab{a}})Yang, Fan, Pan, Xi, Wang, Sun, Keutzer,
  Han, Zaharia, Xu, and Stoica]{yang2026freetoken}
Shuo Yang, Xiaoze Fan, Melissa Pan, Haocheng Xi, Zhe Wang, Shanlin Sun, Kurt
  Keutzer, Song Han, Matei Zaharia, Chenfeng Xu, and Ion Stoica.
\newblock {FreeToken}: Efficient edge-native {MoE} serving with
  bandwidth-adaptive execution.
\newblock \emph{arXiv preprint arXiv:2608.16157}, 2026{\natexlab{a}}.

\bibitem[Yang et~al.(2025)Yang, Kautz, and Hatamizadeh]{yang2025gated}
Songlin Yang, Jan Kautz, and Ali Hatamizadeh.
\newblock {Gated Delta Networks: Improving Mamba2 with Delta Rule}.
\newblock In \emph{International Conference on Learning Representations},
  volume 2025, pages 29687--29707, 2025.
\newblock URL
  \url{https://proceedings.iclr.cc/paper_files/paper/2025/file/4904fad153f6434a7bcf04465d4be2cc-Paper-Conference.pdf}.

\bibitem[Yang et~al.(2026{\natexlab{b}})Yang, Zhao, Yang, Wang, and
  Zhou]{yang2026zipmoe}
Yuchen Yang, Yaru Zhao, Pu~Yang, Shaowei Wang, and Zhi-Hua Zhou.
\newblock {ZipMoE: Efficient On-Device MoE Serving via Lossless Compression and
  Cache-Affinity Scheduling}.
\newblock In \emph{Proceedings of the 43rd International Conference on Machine
  Learning}, volume 306 of \emph{Proceedings of Machine Learning Research},
  pages 147261--147284. PMLR, 2026{\natexlab{b}}.
\newblock URL \url{https://proceedings.mlr.press/v306/yang26ds.html}.

\bibitem[Yu et~al.(2022)Yu, Jeong, Kim, Kim, and Chun]{yu2022orca}
Gyeong-In Yu, Joo~Seong Jeong, Geon-Woo Kim, Soojeong Kim, and Byung-Gon Chun.
\newblock {Orca}: A distributed serving system for {Transformer-Based}
  generative models.
\newblock In \emph{16th USENIX Symposium on Operating Systems Design and
  Implementation (OSDI 22)}, pages 521--538, Carlsbad, CA, July 2022. USENIX
  Association.
\newblock ISBN 978-1-939133-28-1.
\newblock URL \url{https://www.usenix.org/conference/osdi22/presentation/yu}.

\bibitem[Yuan et~al.(2026)Yuan, Ma, and Talati]{yuan2026moe}
Yichao Yuan, Lin Ma, and Nishil Talati.
\newblock {MoE-Lens: Towards the Hardware Limit of High-Throughput MoE LLM
  Serving Under Resource Constraints}.
\newblock In \emph{Proceedings of the 35th International Symposium on
  High-Performance Parallel and Distributed Computing}, pages 415--429. ACM,
  2026.
\newblock \doi{10.1145/3806645.3807594}.
\newblock URL \url{https://doi.org/10.1145/3806645.3807594}.

\bibitem[Zhang et~al.(2026{\natexlab{a}})Zhang, Liu, Wang, Wei, Shan, Chen, and
  Chen]{zhang2025blitzscale}
Dingyan Zhang, Yang Liu, Haotian Wang, Xingda Wei, Yizhou Shan, Rong Chen, and
  Haibo Chen.
\newblock {BlitzScale}: Fast and live large model autoscaling with {O(1)} host
  caching.
\newblock \emph{ACM Transactions on Computer Systems}, May 2026{\natexlab{a}}.
\newblock ISSN 1557-7333.
\newblock \doi{10.1145/3807606}.
\newblock URL \url{http://dx.doi.org/10.1145/3807606}.

\bibitem[Zhang et~al.(2026{\natexlab{b}})Zhang, Wu, Darbari, and
  Hong]{zhang2026wisp}
Jiamu Zhang, Liang Wu, Mayank Darbari, and Liangjie Hong.
\newblock {WiSP: A Working-Set View of Mixture-of-Experts Serving on Extremely
  Low-Resource Hardware}.
\newblock \emph{arXiv preprint arXiv:2606.21868}, 2026{\natexlab{b}}.

\bibitem[Zhang et~al.(2026{\natexlab{c}})Zhang, Yang, Wang, Peng, and
  Wen]{zhang2026efficient}
Rui Zhang, Boxuan Yang, Rongji Wang, Xuemei Peng, and Zeyi Wen.
\newblock {Efficient MoE Inference on Single Consumer-grade GPU with Dynamic
  Expert Caching}.
\newblock In \emph{2026 IEEE International Parallel and Distributed Processing
  Symposium (IPDPS)}, pages 1219--1232. IEEE, 2026{\natexlab{c}}.
\newblock \doi{10.1109/IPDPS65963.2026.00101}.

\bibitem[Zhang et~al.(2025)Zhang, Wang, Zhao, Xiao, Yang, Wang, Jiang, Weng,
  Chen, Shi, Chen, and Yu]{zhang2025janus}
Zhexiang Zhang, Ye~Wang, Yumiao Zhao, Jiayu Xiao, Qianjing Yang, Xiangyu Wang,
  Jingzhe Jiang, Qizhen Weng, Ruichuan Chen, Shaohuai Shi, Yin Chen, and
  Minchen Yu.
\newblock {{Janus}: Disaggregating Attention and Experts for Scalable {MoE}
  Inference}.
\newblock \emph{arXiv preprint arXiv:2512.13525}, 2025.

\bibitem[Zheng et~al.(2026)Zheng, Chen, Yang, Mao, Fan, Pan, Li, Yu, Xu, Zhou,
  Iyer, and Stoica]{zheng2026multi}
William~X. Zheng, Zhongjie Chen, Shuo Yang, Ziming Mao, Xiaoze Fan, Yi~Pan,
  Kunjun Li, Hanfei Yu, Chenfeng Xu, Yang Zhou, Rishabh Iyer, and Ion Stoica.
\newblock Multi-{GPU} {MoE} inference with adaptive expert offloading.
\newblock \emph{arXiv preprint arXiv:2611.10219}, 2026.

\bibitem[Zhu et~al.(2025)Zhu, Jiang, Jin, Wu, Stuardo, Wang, Zhang, Zhou, Wei,
  Cheng, Xiao, Zhang, Liu, Lin, Chang, Ye, Yu, Liu, Jin, and
  Liu]{zhu2025megascale}
Ruidong Zhu, Ziheng Jiang, Chao Jin, Peng Wu, Cesar~A. Stuardo, Dongyang Wang,
  Xinlei Zhang, Huaping Zhou, Haoran Wei, Yang Cheng, Jianzhe Xiao, Xinyi
  Zhang, Lingjun Liu, Haibin Lin, Li-Wen Chang, Jianxi Ye, Xiao Yu, Xuanzhe
  Liu, Xin Jin, and Xin Liu.
\newblock {{MegaScale-Infer}: Efficient Mixture-of-Experts Model Serving with
  Disaggregated Expert Parallelism}.
\newblock In \emph{Proceedings of the ACM SIGCOMM 2025 Conference (SIGCOMM
  '25)}, pages 592--608. ACM, 2025.

\end{thebibliography}
